\pdfoutput=1
\documentclass[10pt]{article}

\PassOptionsToPackage{capitalise}{cleveref}
\usepackage{yinwang_ads}

\def\arxivmode{}

\usepackage{xspace}
\usepackage[shortlabels]{enumitem}
\usepackage{pifont}
\iflatexml\else
  \usepackage{tikz}
  \usetikzlibrary{arrows.meta,calc,shadings}
\fi

\makeatletter
\DeclareRobustCommand\onedot{\futurelet\@let@token\@onedot}
\def\@onedot{\ifx\@let@token.\else.\null\fi\xspace}
\providecommand{\eg}{\emph{e.g}\onedot}

\makeatother

\newcommand{\method}{ReEnact\xspace}
\newcommand{\psizero}{$\Psi_0$\xspace}

\definecolor{specsurf}{RGB}{226,230,236}
\definecolor{specobj}{RGB}{214,140,69}
\definecolor{specrel}{RGB}{52,101,164}
\definecolor{specagent}{RGB}{90,90,110}
\definecolor{specact}{RGB}{46,125,110}
\definecolor{specgrasp}{RGB}{200,40,40}
\definecolor{diveditcol}{RGB}{200,0,0}
\definecolor{divxfercol}{RGB}{0,90,190}

\newif\ifshowrev
\showrevfalse
\ifshowrev
  \definecolor{authY}{RGB}{0,84,190}
  \definecolor{authZ}{RGB}{205,95,0}
  \definecolor{authC}{RGB}{0,128,70}
  \definecolor{authAI}{RGB}{140,60,170}
\else
  \definecolor{authY}{gray}{0}
  \definecolor{authZ}{gray}{0}
  \definecolor{authC}{gray}{0}
  \definecolor{authAI}{gray}{0}
\fi
\colorlet{revA}{authY}\colorlet{revB}{authY}\colorlet{revC}{authY}\colorlet{revG}{authY}\colorlet{revH}{authY}
\colorlet{revI}{authY}\colorlet{revJ}{authY}\colorlet{revYYa}{authY}\colorlet{revYYb}{authY}\colorlet{revYYc}{authY}\colorlet{revYYd}{authY}\colorlet{revYYe}{authY}\colorlet{revYYf}{authY}\colorlet{revYYg}{authY}\colorlet{revYYh}{authY}\colorlet{revYYi}{authY}\colorlet{revYYj}{authY}\colorlet{revYYk}{authY}\colorlet{revYYl}{authY}\colorlet{revYYm}{authY}\colorlet{revYYn}{authY}\colorlet{revYYo}{authY}\colorlet{revYYp}{authY}
\colorlet{revD}{authZ}\colorlet{revT}{authZ}\colorlet{revZHa}{authZ}\colorlet{revZHb}{authZ}
\colorlet{revE}{authC}\colorlet{revF}{authC}\colorlet{revK}{authC}\colorlet{revL}{authC}\colorlet{revCZa}{authC}\colorlet{revCZb}{authC}
\colorlet{revAI}{authAI}
\ifshowrev\IfFileExists{preamble_local.tex}{\input{preamble_local.tex}}{}\fi

\newcommand{\revYYp}[1]{{\color{revYYp}#1}}

\newcommand{\spec}{s}
\newcommand{\Spec}{\mathcal{S}}
\newcommand{\Lib}{\mathcal{L}}
\newcommand{\Ver}{\mathcal{V}}
\newcommand{\Agent}{\mathcal{A}}
\newcommand{\Comp}{\mathcal{C}}
\newcommand{\Emb}{\mathcal{E}}

\newcommand{\xref}{\hat{x}_{1:T}}
\newcommand{\xexe}{x_{1:T}}

\iflatexml\else
  \input{sec/fig_icons}
\fi

\iflatexml\else\shorttitle{Re-enact, Don't Reconstruct}\fi

\title{Re-enact, Don't Reconstruct: Compiling Human Videos\\into Physically Grounded Humanoid Data}

\iflatexml
\author{%
  Zhuo Chen\thanks{Zhuo Chen, Yuyu Yang, and Heyang Zhang contributed equally. Jin Pan is the corresponding author.} \\ Yinwang Intelligent Technology \and
  Yuyu Yang \\ Yinwang Intelligent Technology \and
  Heyang Zhang \\ Yinwang Intelligent Technology \and
  Chengkun Li \\ The Chinese University of Hong Kong \and
  Chenglei Li \\ Yinwang Intelligent Technology \and
  Zhongxing Ren \\ Yinwang Intelligent Technology \and
  Haoyu Lei \\ Yinwang Intelligent Technology \and
  Ling Ding \\ Yinwang Intelligent Technology \and
  Yi Gu \\ Yinwang Intelligent Technology \and
  Peng Su \\ Yinwang Intelligent Technology \and
  Jin Pan \\ Yinwang Intelligent Technology}
\else
\author[1,*]{Zhuo~Chen}
\author[1,*]{Yuyu~Yang}
\author[1,*]{Heyang~Zhang}
\author[2]{Chengkun~Li}
\author[1]{Chenglei~Li}
\author[1]{Zhongxing~Ren}
\author[1]{\\Haoyu~Lei}
\author[1]{Ling~Ding}
\author[1]{Yi~Gu}
\author[1]{Peng~Su}
\author[1,\dagger]{Jin~Pan}

\affiliation[1]{Yinwang Intelligent Technology}
\affiliation[2]{The Chinese University of Hong Kong}

\contribution[*]{Equal contribution}
\contribution[\dagger]{Corresponding author}
\fi

\abstract{%
Useful demonstrations for humanoid learning span diverse scenes and tasks, satisfy physical constraints, and carry dense per-frame annotations.
Human videos are a scalable source, typically used by reconstructing and retargeting human and object motion.
However, monocular reconstruction errors often leave the robot penetrating surfaces or losing contact, and the problem becomes ill-posed in egocentric views where most of the body is out of sight.
We argue that human video is most valuable for \emph{what happens} (scene, objects, and actions) rather than \emph{how pixels move}.
We present \method, a data engine that re-enacts human videos at the task level instead of reconstructing them.
From a first- or third-person video, a coding agent writes a task specification that a physics-aligned compiler synthesizes and repairs into verified whole-body dexterous motion before rendering.
Rendering synchronized multi-view images and multimodal annotations from this single motion ensures exact image--label alignment in simulation.
Each demonstration is diversified at two label-preserving levels: re-verified specification edits vary objects, layouts, and timing, while depth-conditioned sim-to-real transfer varies visual appearance.
Using RGB alone without 3D scene or object priors, \method produces physically feasible demonstrations across household tasks where 4D reconstruction fails.
On a public 17-task humanoid benchmark, a VLA trained on re-enactments of the benchmark's demonstration videos outperforms the same VLA trained on the demonstrations themselves, and multi-view renders compiled from human videos support closed-loop post-training across unseen scenes without teleoperation.%
\iflatexml\par Project website: \url{https://bigdraw.github.io/ReEnact/}\fi
}
\checkdata[Project Website]{\url{https://bigdraw.github.io/ReEnact/}}

\begin{document}
\maketitle

\input{sec/teaser}

\clearpage
\section{Introduction}
\label{sec:intro}
\enlargethispage{1.2\baselineskip}

Training generalist policies for humanoids with dexterous hands benefits from demonstrations that combine diverse scenes and tasks, physical feasibility, and dense multimodal annotations (states, actions, depth, masks, camera poses, and torques).
Teleoperation provides valid, labeled trajectories, but is costly to scale across rooms and tasks.
Unlabeled human video scales easily across everyday activities, yet lacks action labels and cannot be executed directly on a robot.

\begin{figure}[!htbp]
  \centering
  \iflatexml
    \includegraphics[width=0.72\linewidth]{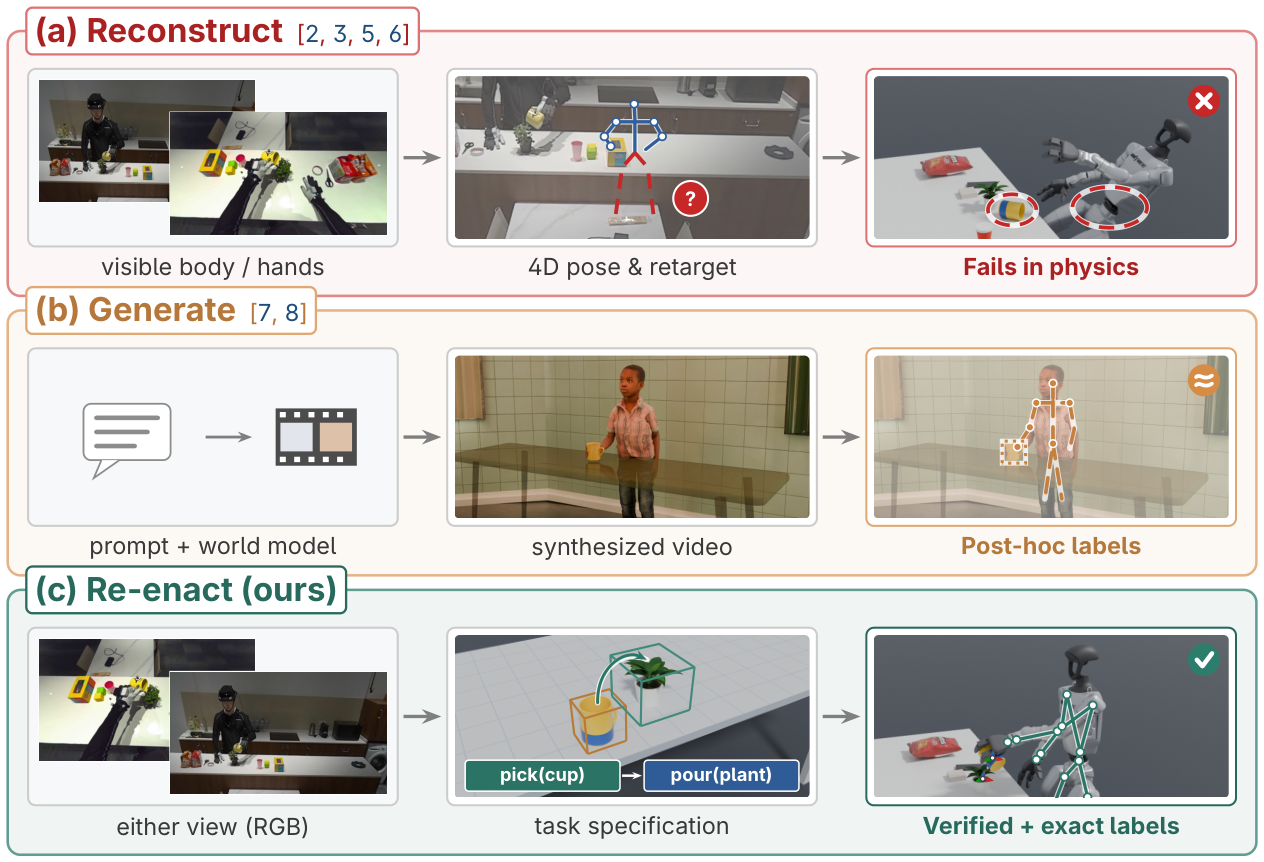}
  \else
    \begin{minipage}{0.68\linewidth}
      \input{sec/fig_routes}
    \end{minipage}
  \fi
  \caption{\textbf{Three routes to humanoid data from video.}
  (a) Reconstruction from third-person or egocentric video~\cite{allshire2025videomimic,cao2026hsimul3r,v2d,wang2026egoinfinity} suffers from monocular occlusion and embodiment mismatch, leaving retargeted motions penetrating surfaces or losing contact.
  (b) Generation~\cite{jang2025dreamgen,xie2026grail} synthesizes pixels first and relies on post-hoc inverse dynamics or 4D reconstruction.
  (c) \method parses the video into a 3D task specification, compiles whole-body motion verified by kinematic ($V_{\text{kin}}$) and dynamic ($V_{\text{dyn}}$) checks, and renders exact multi-view labels from the accepted motion.}
  \label{fig:positioning}
\end{figure}

Two families of methods try to bridge this gap (\cref{fig:positioning}).
\emph{Reconstruction} pipelines recover 4D human, hand, and object motion from video and retarget it to the humanoid~\cite{allshire2025videomimic,wang2026egoinfinity,liu2026egoengine,cao2026hsimul3r,v2d}.
Under monocular depth ambiguity, occlusion, and embodiment mismatch, retargeted trajectories often penetrate objects or the floor and cause tracking controllers to fail; in egocentric views, where the lower body is out of sight, full-body motion must be inferred from head motion and intermittently visible hands.
\emph{Generation} pipelines synthesize interaction videos with a world model~\cite{jang2025dreamgen,xie2026grail} and estimate labels afterwards via inverse dynamics or 4D reconstruction, inheriting post-hoc label noise or retargeting errors.

For generating robot training data, the essential signal in a human video is \emph{what happens}: the scene layout, object locations and roles, and the sequence of actions.
Because task semantics do not depend on camera placement, putting a box on a table is the same task whether filmed across the room or from the actor's head.
Keeping only the task avoids ill-posed pixel-to-motion recovery while trading away only the human's exact trajectory, which a differently proportioned humanoid cannot follow directly.
Motion can instead be synthesized from a structured program and checked for collisions, foot support, joint limits, and contact forces before rendering.
Recent coding agents already author 3D scenes and behaviors as code~\cite{shen2026embodiedswe,li2026videococo,tang2026video2world}, making it practical to extract such programs from video.

\method realizes this idea as a data engine for task-level video re-enactment (\cref{fig:teaser,fig:overview}).
From an uncalibrated first- or third-person video, a coding agent writes a declarative specification of the scene and actions, and a deterministic compiler turns it into whole-body dexterous motion.
Because simplified point-mass approximations err beyond narrow single-support margins, the compiler embeds load-aware floating-base inverse dynamics into balance planning, while structured failure reports drive repair by the compiler and agent.
Accepted motions are rendered from egocentric, third-person, or arbitrary cameras with matching labels, and varied at two levels: re-verified 3D specification edits to objects and layouts, and depth-conditioned sim-to-real transfer across lighting, materials, and backgrounds.

We evaluate \method on dual-view household clips from ACE~\cite{ace_data} against representative reconstruction pipelines: GRAIL's 4D reconstruction and retargeting backend~\cite{xie2026grail} on room views and V2D~\cite{v2d} on egocentric views.
Even when baselines receive ACE's scanned object meshes, neither yields physically feasible dexterous trajectories on the evaluated clips, whereas \method succeeds on 87--89\% from RGB alone (91\% on clips held out until the system was frozen), with a similar gap on each baseline's released data.
To test whether re-enacted motion is also better training data, we re-enact the demonstration videos of the public SIMPLE benchmark~\cite{simple_sim} without reading their recorded commands.
Under an identical training recipe, replacing the benchmark's 17-task training set with these re-enactments raises the closed-loop success of the humanoid VLA \psizero~\cite{wei2026psi0} from 62.4\% to 66.6\% (and by $+9.2$ points to 68.8\% on SIMPLE's 16-task multi-task benchmark), whereas replaying the recorded commands in perturbed scenes lowers it to 58.2\%.
Trained only on \method trajectories compiled from human videos, \psizero reaches 86\% success in distribution and 55.0\% across unseen scenes with synchronized multi-view renders.\looseness=-1

\vspace{-0.2em}
\paragraph{Contributions}
\begin{itemize}[leftmargin=1.35em,itemsep=0.8pt,topsep=1pt,parsep=0pt]
  \item \emph{Task-level video re-enactment:} a data engine compiling uncalibrated first- or third-person RGB videos into physically feasible humanoid demonstrations without per-video 3D priors or visible human bodies.
  \item \emph{Physics-aligned motion compilation:} a deterministic whole-body compiler that embeds load-aware floating-base inverse dynamics into balance planning, paired with compiler- and agent-level repair.
  \item \emph{Two-level label-preserving diversity:} re-verified 3D specification edits to objects, layouts, timing, and gait, combined with depth-conditioned appearance transfer.
  \item \emph{Feasibility and policy evaluation:} 87--89\% physical feasibility on household clips where 4D reconstruction fails; re-enacted demonstrations that train a stronger closed-loop humanoid VLA than the original demonstrations of a public 17-task benchmark under a controlled recipe; and zero-teleoperation VLA post-training across unseen scenes.
\end{itemize}

\section{Related Work}
\label{sec:related}

\paragraph{From videos to simulation by reconstruction}
Real-to-sim pipelines recover scenes and trajectories directly from video: Video2Policy~\cite{ye2025video2policy} reconstructs manipulation scenes for reinforcement learning, Lucida~\cite{qin2026lucida} parses clips into composable 3D assets, VideoMimic~\cite{allshire2025videomimic} tracks human motion against static geometry, and HSImul3R~\cite{cao2026hsimul3r} refines human--scene contact in simulation under static-background assumptions.
As Video2World~\cite{tang2026video2world} notes, visual similarity in reconstructed worlds often falls short of functional validity. We instead synthesize and verify motion directly from task semantics.

\paragraph{From egocentric and any-view videos to robot data}
Because head cameras hide most of the body, EgoAllo~\cite{yi2025egoallo} infers body pose from head motion and hands, whereas EgoHumanoid~\cite{shi2026egohumanoid,chen2026egohumanoidv2} uses wearable capture rigs.
For manipulation, EgoInfinity~\cite{wang2026egoinfinity} retargets 4D hand--object tracks from near-static cameras, V2D~\cite{v2d} reconstructs hands, objects, and moving cameras before whole-body planning, and EgoEngine~\cite{liu2026egoengine} and EgoMatrix~\cite{wang2026egomatrix} synthesize bimanual demonstrations from egocentric tracks.
These methods still depend on observed hand or body tracks, whereas task specifications allow whole-body compilation even when neither stays in view.

\paragraph{Video models as humanoid data generators}
DreamGen~\cite{jang2025dreamgen} synthesizes robot videos with a world model and estimates actions afterwards via inverse dynamics, while GRAIL~\cite{xie2026grail} rolls out human interactions inside a specified 3D scene before applying 4D reconstruction and G1 retargeting.
The former relies on approximate post-hoc action labels and the latter inherits reconstruction and retargeting errors; compiling a verified 3D specification produces motion and exact simulation labels together.

\paragraph{Coding agents and procedural generation}
Coding agents have been used to solve simulation tasks~\cite{shen2026embodiedswe}, design humanoid policies as code~\cite{choi2026hugo}, synthesize fixed-base or bimanual manipulation~\cite{jing2025humanoidgen,wang2026dexagent}, and guide video generation~\cite{li2026videococo}, alongside procedural platforms~\cite{yin2026geniesim}, digital-cousin scene generation~\cite{dai2024acdc}, and demonstration-multiplying planners~\cite{lin2026humanoidmimicgen}.
Our agent converts unscripted human videos into declarative specifications for a shared whole-body planner, supporting structured edits to objects, layouts, timing, and gait without per-task control scripts or teleoperated seeds.

\paragraph{Feasible whole-body motion}
Humanoid dynamic balance is governed by the zero-moment point (ZMP)~\cite{vukobratovic2004zmp} under rigid-body inverse dynamics~\cite{featherstone2008rbda,todorov2012mujoco}, while learned controllers~\cite{luo2025sonic} track kinematic references. Because point-mass approximations often violate whole-body dynamics at contact transitions, our compiler uses floating-base inverse dynamics with held loads inside the balance loop.

\paragraph{Control-conditioned video transfer}
Structure-conditioned video models~\cite{nvidia2025cosmostransfer1,nvidia2025cosmos25,nvidia2026cosmos3} translate simulation renders into photorealistic video under depth, edge, or mask control.
We use depth-conditioned transfer only for visual appearance: changing objects or layouts in pixel space would break label alignment, so structural edits are made in the 3D specification.

\section{Method}
\label{sec:method}

\subsection{Problem Formulation}
\label{sec:problem}

\begin{figure}[!htb]
  \centering
  \iflatexml
    \includegraphics[width=\linewidth]{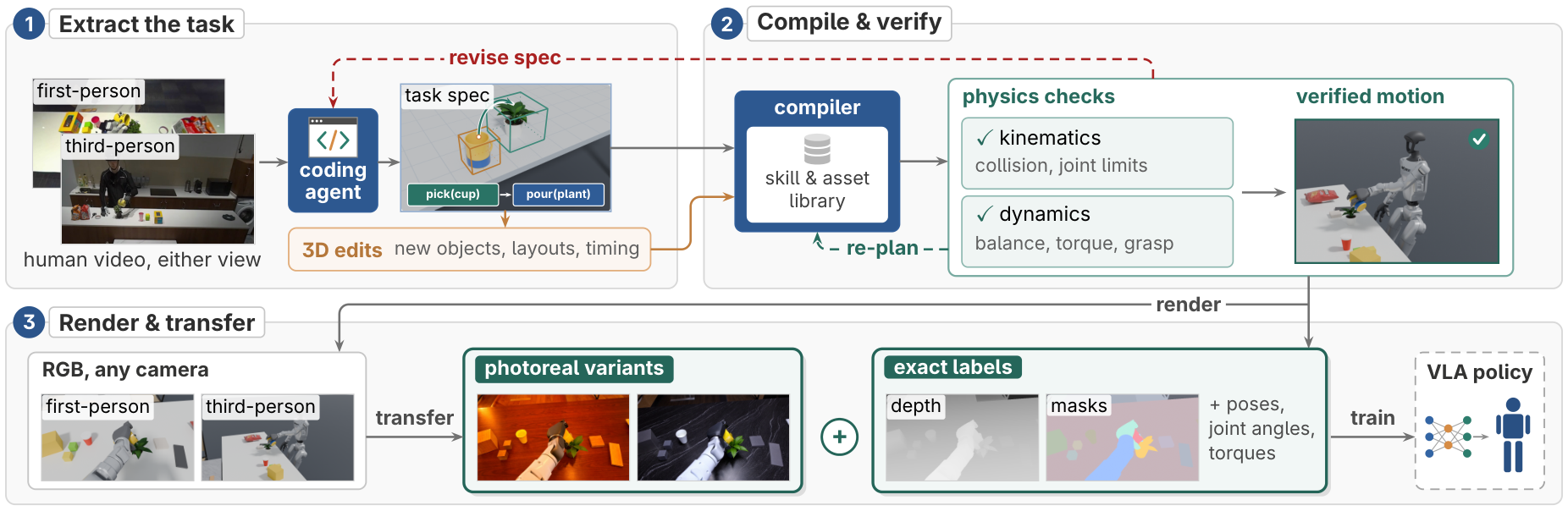}
  \else
    \input{sec/fig_overview}
  \fi
  \caption{\textbf{Overview of \method.}
  (1) A coding agent writes a 3D task specification from a first- or third-person video; 3D edits create new objects, layouts, and timing (\cref{sec:semantic,sec:augment}).
  (2) A deterministic compiler turns each specification into whole-body motion that must pass kinematic and dynamic checks; failures trigger local re-planning or a revised specification (\cref{sec:synthesis}).
  (3) The verified motion is rendered from any camera with exact labels; appearance transfer produces photoreal variants that reuse them, and the resulting data train VLA policies (\cref{sec:grounding,sec:exp_policy}).}
  \label{fig:overview}
\end{figure}

Given an uncalibrated first- or third-person human RGB video $v$ and a target humanoid $\Emb$ with dexterous hands and $J$ joints, \method compiles $v$ into a dataset of physically feasible, densely annotated multi-view demonstrations $\mathcal{D}(v)$ across variations in scene structure, camera viewpoint, and visual appearance (\cref{fig:overview}).
Rather than estimating pixel flow or human pose, a coding agent $\Agent$ translates $v$ into a declarative \emph{specification} $\spec\in\Spec$ describing the scene layout, objects, and timed task primitives (\cref{sec:semantic}).
A deterministic compiler $\Comp$ equipped with a skill and asset library $\Lib$ maps $\spec$ to a reference robot--object trajectory $\xref=\Comp(\spec)$, which is gated and repaired under kinematic and dynamic checks $\Ver$ (\cref{sec:synthesis}) to yield an \emph{accepted} motion $\xexe$.
From $\xexe$, a 3D renderer $R$ exports synchronized egocentric and third-person views $O_{\text{sim}}$ and ground-truth labels $Y$ (16-bit depth $D$, instance masks, camera intrinsics and extrinsics $(K,T_t)$, joint angles $q_t\in\mathbb{R}^{J}$ and torques $\tau_t$, and 6D object poses), after which a depth-conditioned video model $g$ transfers visual appearance (\cref{sec:grounding}).

\subsection{Target Properties}
\label{sec:properties}

We design $v\mapsto\mathcal{D}(v)$ to satisfy three properties:
\begin{description}[leftmargin=0pt,itemsep=1pt,topsep=2pt,font=\normalfont\bfseries]
  \item[P1 Physically feasible.] $\xexe$ avoids mesh interpenetration within millimeter tolerances, respects joint position and speed limits, keeps the zero-moment point (ZMP)~\cite{vukobratovic2004zmp} inside the support polygon and ground forces within friction cones, stays within joint torque caps, and maintains stable grasps.
  \item[P2 Exact labels.] Visual observations and all multimodal labels $Y$ are derived from the same verified motion $\xexe$.
  \item[P3 Editable.] Modifying objects, layout, timing, or gait style in $\spec$ either yields a new sequence satisfying P1 and P2, or is rejected before rendering.
\end{description}

\Cref{tab:properties} contrasts four paradigms on P1--P3.
Video generation with post-hoc inverse dynamics yields unverified pixels and approximate labels.
4D reconstruction tracks observed human trajectories, inheriting monocular penetration and balance errors while locking the scene to the source video; world-model pipelines such as GRAIL add prompt-level scene setup but still rely on 4D reconstruction and retargeting.
Re-enactment accepts either viewpoint, verifies rigid-body kinematics and dynamics prior to rendering, and edits scenes natively in 3D.

\begin{table}[htbp]
  \centering
  \caption{\textbf{Comparison of video-to-data paradigms on P1--P3.}
  P1 distinguishes unverified outputs (--), controller-\emph{tracked} noisy reconstructions, and motions \emph{verified} for kinematics and dynamics before rendering; P2 compares post-hoc \emph{estimated} versus simulation-\emph{exact} annotations; P3 reflects 3D scene and object editability without invalidating labels.}
  \label{tab:properties}
  \small
  \renewcommand{\arraystretch}{1.15}
  \setlength{\tabcolsep}{10pt}
  \begin{tabular}{@{}llccc@{}}
    \toprule
    \sffamily\bfseries Route & \sffamily\bfseries Input view & \sffamily\bfseries P1 (physics) & \sffamily\bfseries P2 (labels) & \sffamily\bfseries P3 (edit) \\
    \midrule
    Generate + label & none (prompt) & -- & estimated & weak \\
    4D recon.\ (real video) & visible body/hands & tracked & exact & weak \\
    World model + 4D recon. & none (scene spec) & tracked & exact & medium \\
    \midrule
    \ywrowhighlight
    \textbf{Re-enact (ours)} & \textbf{either} & \textbf{verified} & \textbf{exact} & \textbf{strong} \\
    \bottomrule
  \end{tabular}
\end{table}

\subsection{From Video to a Task Specification}
\label{sec:semantic}

\begin{figure}[htbp]
  \centering
  \iflatexml
    \includegraphics[width=\linewidth]{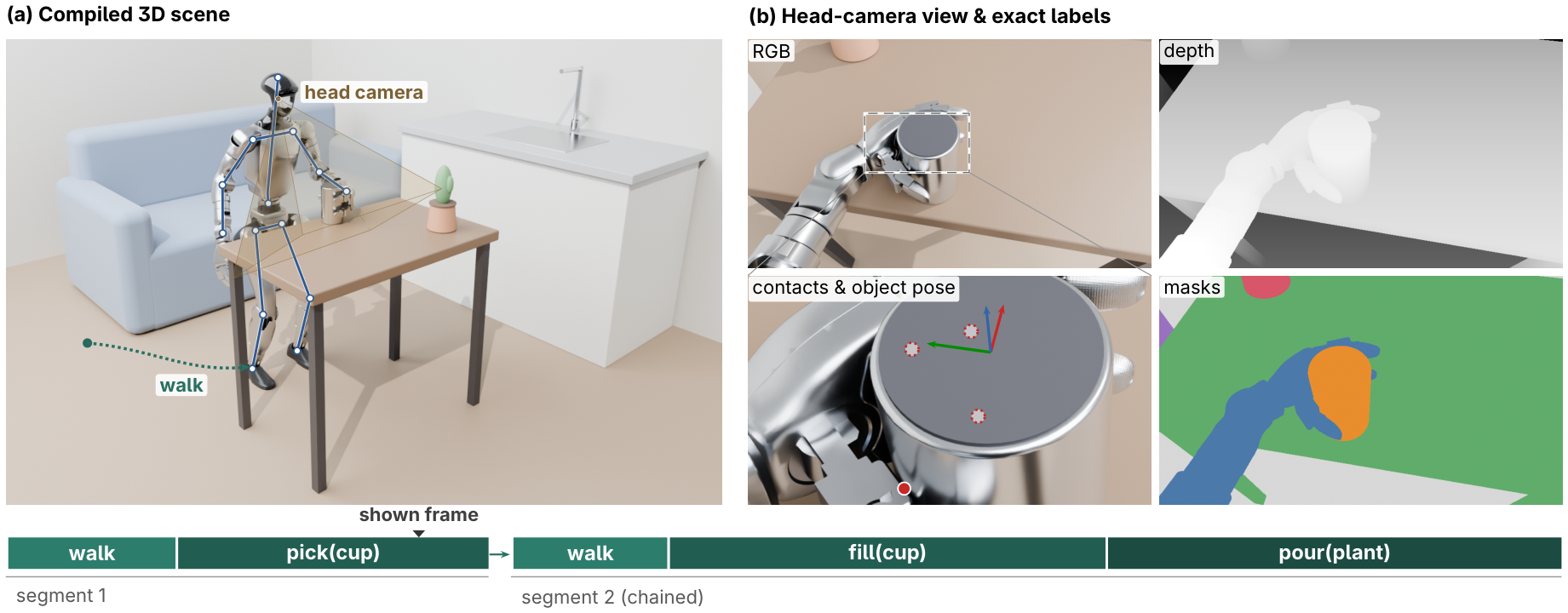}
  \else
    \resizebox{\linewidth}{!}{\input{sec/fig_spec}}
  \fi
  \caption{\textbf{From task specification to synchronized multimodal data.}
  (a) Third-person view of the instantiated 3D scene at the \emph{shown frame}, overlaying the walking path, verified whole-body pose, and head-camera frustum.
  (b) Corresponding head-camera RGB, depth, masks, and grasp close-up with object pose and finger contacts (solid: visible; hollow: occluded).
  Bottom: multi-step tasks split into chained action segments, each continuing from the final state of the previous one.}
  \label{fig:spec}
\end{figure}

\method decouples visual perception from physical motion synthesis by first parsing the video into a specification, $\spec=\Agent(v;\Lib)$ (\cref{fig:spec}).
Inspecting sampled video frames alone, $\Agent$ logs hand--object contact transitions and body locomotion events, splitting long takes into chained segments at sub-task boundaries.
A shared scene block specifies furniture, articulated fixtures (faucets, doors, drawers), and manipulable objects with their category, appearance, dimensions, and support relations, preserving room topology while scaling surface heights to $\Emb$.
Each segment initializes from the final state of the preceding segment and schedules timed primitives (\eg, walking, pick-and-place, pouring, articulated opening/closing).

\paragraph{Viewpoint invariance}
No field of $\spec$ requires a visible human body or continuously visible hands.
Room cameras reveal global layout and interactions directly; in egocentric clips, $\Agent$ accumulates room layout as the camera sweeps the environment, initializes robot heading from camera orientation, and infers actions from intermittent hand contacts and object-state changes.
Monocular estimates of object dimensions or placement remain approximate and change the instantiated 3D scene; however, because motion is synthesized and verified directly within that instantiated scene rather than retargeted from video pixels, estimation noise does not corrupt the physical validity of accepted trajectories.

\subsection{Compiling and Verifying Motion}
\label{sec:synthesis}

\paragraph{Skill and asset library}
The library $\Lib$ specifies the robot's supported actions and geometric limits: a capability table defines primitives and bounds (graspable dimensions, reachable surface heights, walking speeds), a verb table maps observed human actions to supported primitives, and an appearance-indexed catalog supplies 3D object and furniture meshes.

\paragraph{Motion compiler}
Given $\spec$, the deterministic compiler $\Comp$ generates footstep, pelvis, hand, and finger trajectories, solving whole-body inverse kinematics (IK) frame by frame under joint-velocity limits.
Candidate one-hand grasps are scored by kinematic reachability and posture naturalness under an arm prior fit to teleoperation data of the same robot~\cite{unitree_g1dex3}.

\paragraph{Load-aware inverse-dynamics balance}
After the initial IK pass, $\Comp$ shifts the pelvis horizontally so the ZMP lies inside the support polygon with a safety margin, then re-solves whole-body IK.
Point-mass approximations with finite-difference accelerations and ignored object loads often fail under the narrow single-support margins of bipedal walking.
To close this planner--verifier mismatch, we align the balance loop directly with dynamic verification through four components (\cref{tab:ablation}a):
(i)~\emph{Savitzky--Golay derivatives}~\cite{savitzky1964smoothing} suppress single-frame finite-difference acceleration spikes;
(ii)~\emph{load-aware floating-base inverse dynamics}~\cite{featherstone2008rbda,carpentier2019pinocchio} computes full-body ZMP including held objects and interaction wrenches;
(iii)~\emph{iterative refinement} alternates millimeter-scale pelvis updates with whole-body IK to resolve nonlinear posture--CoM coupling; and
(iv)~\emph{cross-segment blending} propagates residual end-of-segment pelvis offsets smoothly into the next segment.

\paragraph{Hierarchical checks}
Verification $\Ver$ executes four gates ordered by computational cost so invalid drafts fail early (thresholds in \cref{sec:supp_checks}).
$V_{\text{spec}}$ validates $\spec$ against capability bounds prior to planning, and $V_{\text{pre}}$ verifies stance-to-target IK reachability for every grasp and placement.
$V_{\text{kin}}$ checks every frame of $\xref$ for mesh interpenetration, joint position and speed limits, hand tracking error, foot slip, and object support.
$V_{\text{dyn}}$ evaluates full rigid-body inverse dynamics~\cite{todorov2012mujoco} for ZMP margin, friction-cone compliance, and joint torque limits, and runs robot--object co-simulation to verify that torque-limited fingers retain grasped objects and released objects settle stably.

\paragraph{Two-tier closed-loop repair}
During per-video generation, $\Comp$, $\Ver$, and $\Lib$ remain frozen.
When a draft fails $V_{\text{spec}}$, $V_{\text{pre}}$, or $V_{\text{kin}}$, a structured report $\mathrm{fb}(\cdot)$ pinpointing the failed check, frame, action, and links prompts $\Agent$ to revise the specification for up to $K$ rounds:
\begin{equation}
  \spec^{(k+1)}=\Agent\big(\spec^{(k)},\,\mathrm{fb}(\Ver(\Comp(\spec^{(k)})));\,\Lib\big).
  \label{eq:search}
\end{equation}
When a kinematically valid trajectory $\xref$ fails $V_{\text{dyn}}$, $\Comp$ first performs bounded local re-planning (adjusting action pace, stance placement, or grasp selection) before escalating unresolved failures to $\Agent$ via \cref{eq:search}.
Sequences still failing any gate are discarded, enforcing P1 in simulation.

\subsection{Rendering and Appearance Transfer}
\label{sec:grounding}

For each passing trajectory, the accepted motion $\xexe$ combines the verified body trajectory with co-simulated finger angles and released-object dynamics, while held objects move rigidly with the grasping hand.
Renderer $R$ exports simulation RGB views $O_{\text{sim}}$ and ground-truth labels $Y$ from this single $\xexe$, satisfying P2 by construction.
The egocentric camera matches the robot's physical head mount and intrinsics, and because the entire scene exists in 3D, synchronized third-person or arbitrary auxiliary cameras are rendered with exact labels without additional motion planning.

\paragraph{Depth-conditioned appearance transfer}
To bridge the visual sim-to-real gap while reusing $Y$, a video transfer model conditioned on rendered depth $D$ synthesizes photorealistic sequences $O=g(O_{\text{sim}},D)$ at identical frame count and rate.
Depth conditioning anchors foreground and scene geometry so $O$ remains geometrically aligned with $Y$ across diverse lighting, surface textures, and backgrounds.
To filter foreground hallucinations, we retain a transferred clip only when instance masks~\cite{liu2024groundingdino,ravi2024sam2} and relative depth~\cite{chen2025videodepthanything} estimated on $O$ agree with those estimated on $O_{\text{sim}}$ (\cref{sec:exp_diversity}).

\subsection{Specification-Level Diversity}
\label{sec:augment}

Complementing appearance variation from $g$, structural diversity comes from editing the declarative specification $\spec$ (\cref{fig:overview}, top-left).
Programmatic edits swap objects within the same functional category, perturb placements and add distractors, change surface material presets, and vary action pacing or gait style.
Every edited specification $\spec'$ passes through compilation and verification (\cref{sec:synthesis}) before rendering, so admitted variants satisfy P1 and P2 (realizing P3), whereas structural edits in pixel space would invalidate 3D labels.

\subsection{Implementation Details}
\label{sec:impl}

The agent $\Agent$ uses Claude Opus 5.5 in Cursor, sampling video at up to 4\,fps over eleven locomotion and manipulation primitives (listed in \cref{sec:supp_spec}), with \revYYp{$K$ revision rounds bounded by a session time budget (mostly $K\leq3$)} and three local re-planning attempts.
A session takes 32\,min on average, or about 51\,min per accepted sequence when rejected attempts are counted (\cref{sec:supp_tiers}).
Offline, new primitives and paired checks enter $\Comp$, $\Ver$, and $\Lib$ only after passing regression tests on our benchmark suite without degradation.
Kinematics run in Pinocchio~\cite{carpentier2019pinocchio} and dynamic checks in MuJoCo with official Unitree G1 and Dex3-1 models~\cite{unitree_ros}.
3D assets draw from GSO~\cite{downs2022gso}, YCB~\cite{calli2015ycb}, Objaverse~\cite{deitke2023objaverse}, Poly Haven, and procedural meshes.
Trajectories are planned at 20\,fps and rendered in Blender 4.2~\cite{blender42} by default (50\,Hz in Isaac Sim~\cite{mittal2023orbit} for VLA training in \cref{sec:exp_policy}), and stylized via 4-step distilled Cosmos3-Nano-Sim-Transfer~\cite{nvidia2026cosmos3,nvidia2026cosmossim} conditioned on depth.

\section{Experiments}
\label{sec:experiments}

We evaluate \method on four fronts: physical feasibility against 4D reconstruction (\cref{sec:exp_reenact}), sensitivity to geometric overlap and compiler ablations (\cref{sec:exp_ablation}), geometry preservation under two-level diversity (\cref{sec:exp_diversity}), and closed-loop humanoid VLA policy learning, including a controlled comparison with the original demonstrations of a public benchmark (\cref{sec:exp_policy}).

\subsection{Setup}
\label{sec:setup}

\paragraph{Embodiment}
The target robot $\Emb$ is a Unitree G1 equipped with two three-fingered Dex3-1 hands ($J=43$: 12 leg, 3 waist, 14 arm, and 14 hand joints), modeled with its official URDF and MJCF specifications~\cite{unitree_ros}.

\paragraph{Source videos}
We evaluate across over 70 dual-view household clips from ACE~\cite{ace_data}, captured simultaneously by head-mounted and room cameras across walking, pushing and doors/drawers, pick-and-place, and carrying, so each task can be read from either viewpoint; \method sees raw RGB only and authors one specification per viewpoint without access to ACE's 3D annotations.

\paragraph{Baselines}
We compare against representative third-person and egocentric reconstruction pipelines running untuned official code:
GRAIL~\cite{xie2026grail} is a world-model pipeline whose metric 4D human--object reconstruction and G1 retargeting backend we run on room-camera videos supplied with ACE's scanned object meshes, camera calibration, and table geometry;
V2D~\cite{v2d} reconstructs hands, objects, and moving cameras from egocentric video given object meshes before planning whole-body motion.
We evaluate under two complementary settings (\cref{tab:reenact}): on ACE (\method across both viewpoints; each baseline on events from its viewpoint), and in each baseline's native domain to rule out capture-rig shift, covering nearly all of the 20-episode public V2D Challenge split~\cite{v2d_challenge} alongside an equal-sized subset of released GRAIL motions paired with \method on the same videos.
Every method makes one unassisted attempt per video and viewpoint; for \method, this is one session with its automated repair loop.

\paragraph{Metrics}
\emph{Outputs} record whether a method produces all 43 robot joints, object trajectories, a simulation-ready scene, and a timeline covering at least 90\% of the clip.
\emph{Kinematic feasibility} (Kin.) tests geometric proximity and bounds (penetration, foot-sinking/slip, joint position/velocity limits, hand--object proximity, and support) without checking forces.
Our primary metric, \emph{physical feasibility} (Phys.), is the percentage of attempts delivering all outputs and passing both Kin.\ and $V_{\text{dyn}}$ (\cref{sec:synthesis}), measuring rigid-body dynamic and grasp feasibility in simulation.

\subsection{Re-enactment versus Reconstruction}
\label{sec:exp_reenact}

\begin{figure}[!htb]
  \centering
  \iflatexml
    \includegraphics[width=\linewidth]{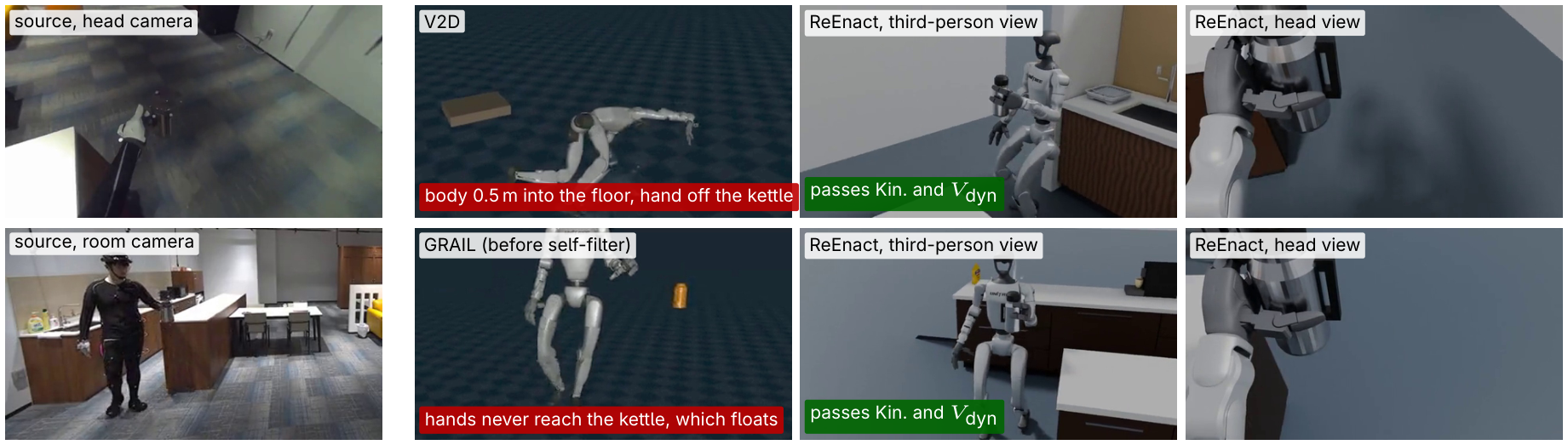}
  \else
    \resizebox{\linewidth}{!}{\input{sec/fig_compare}}
  \fi
  \caption{\textbf{Qualitative comparison on one dual-view ACE~\cite{ace_data} event} (carrying a kettle).
  Top (head camera): V2D's planned humanoid sinks 0.5\,m into the floor while its hand detaches from the kettle; \method stably grasps and carries it, rendered from both third-person and head views.
  Bottom (room camera): GRAIL's internal filter rejects its reconstruction; inspected before self-filtering, its hands never reach the floating kettle.
  Baseline frames match source timestamps; \method executes more conservatively and is shown at the matching task phase.}
  \label{fig:compare}
\end{figure}

\Cref{tab:reenact} summarizes quantitative pass rates, and \cref{fig:compare} visualizes one dual-view ACE clip.
Despite receiving ground-truth object meshes, neither reconstruction pipeline produces a physically feasible trajectory on the evaluated ACE clips: GRAIL yields none (missing non-rigid/articulated meshes, undetected interactions, or rejection by its own validity filter), while all produced V2D trajectories violate Kin.\ due to joint-limit breaches, sunk feet, or lost hand--object contact.
Using uncalibrated RGB alone, \method achieves 88.7\% (room camera) and 87.3\% (head camera) physical feasibility, ranging from 78.1\% on pushing and doors/drawers to 100\% on walking (\cref{sec:supp_ablation}).
Residual failures stem from tight clearances around articulated doors/drawers, insufficient finger friction in co-simulation, and arm IK branch switches during placement.

\begin{table}[!htb]
  \centering
  \caption{\textbf{Re-enactment versus reconstruction} (one unassisted attempt per video; pass rates in \%).
  Top block: dual-view ACE household clips. Bottom block: each baseline's native benchmark---GRAIL motions (post-filtered by GRAIL) and public V2D Challenge episodes~\cite{v2d_challenge}---paired with \method on the same videos.
  Outputs: 43-DoF robot (GRAIL hands only open/close), object (Obj.) tracks, simulation scene (GRAIL: table only), and timeline.}
  \label{tab:reenact}
  \small
  \setlength{\tabcolsep}{7.5pt}
  \renewcommand{\arraystretch}{1.12}
  \def\yes{$\checkmark$}\def\no{$\times$}%
  \begin{tabular}{@{}llcccccc@{}}
    \toprule
    & & \multicolumn{4}{c}{\sffamily\bfseries Outputs} & & \\
    \cmidrule(lr){3-6}
    \sffamily\bfseries Setting / View & \sffamily\bfseries Method & \sffamily\bfseries Robot & \sffamily\bfseries Obj. & \sffamily\bfseries Scene & \sffamily\bfseries Time & \sffamily\bfseries Kin.\,(\%)\,$\uparrow$ & \sffamily\bfseries Phys.\,(\%)\,$\uparrow$ \\
    \midrule
    \multicolumn{8}{@{}l}{\emph{Dual-view ACE household clips}} \\
    \multirow{2}{*}{Room camera}
      & GRAIL~\cite{xie2026grail}        & \no & \no & \no & \no & 0.0 & 0.0 \\
      & \cellcolor{yinwangtint}\textbf{\method} & \cellcolor{yinwangtint}\yes & \cellcolor{yinwangtint}\yes & \cellcolor{yinwangtint}\yes & \cellcolor{yinwangtint}\yes & \cellcolor{yinwangtint}94.4 & \cellcolor{yinwangtint}\textbf{88.7} \\
    \cmidrule(lr){1-8}
    \multirow{2}{*}{Head camera}
      & V2D~\cite{v2d}                   & \yes & \yes & \no & \yes & 0.0 & 0.0 \\
      & \cellcolor{yinwangtint}\textbf{\method} & \cellcolor{yinwangtint}\yes & \cellcolor{yinwangtint}\yes & \cellcolor{yinwangtint}\yes & \cellcolor{yinwangtint}\yes & \cellcolor{yinwangtint}91.5 & \cellcolor{yinwangtint}\textbf{87.3} \\
    \midrule
    \multicolumn{8}{@{}l}{\emph{Native baseline benchmarks (paired on the same videos)}} \\
    \multirow{2}{*}{GRAIL data}
      & GRAIL, released                  & \no & \yes & \no & \yes & 52.9 & 0.0 \\
      & \cellcolor{yinwangtint}\textbf{\method} & \cellcolor{yinwangtint}\yes & \cellcolor{yinwangtint}\yes & \cellcolor{yinwangtint}\yes & \cellcolor{yinwangtint}\yes & \cellcolor{yinwangtint}88.2 & \cellcolor{yinwangtint}\textbf{88.2} \\
    \cmidrule(lr){1-8}
    \multirow{2}{*}{V2D data}
      & V2D, run by us                   & \yes & \yes & \no & \yes & 0.0 & 0.0 \\
      & \cellcolor{yinwangtint}\textbf{\method} & \cellcolor{yinwangtint}\yes & \cellcolor{yinwangtint}\yes & \cellcolor{yinwangtint}\yes & \cellcolor{yinwangtint}\yes & \cellcolor{yinwangtint}76.5 & \cellcolor{yinwangtint}\textbf{76.5} \\
    \bottomrule
  \end{tabular}
\end{table}

\paragraph{Held-out clips and semantic fidelity}
These rates do not come from tuning on the evaluated clips: on ACE clips held out until $\Comp$, $\Ver$, and $\Lib$ were frozen, \emph{Phys.} reaches 91.1\% (86.0\% on clips seen during development).
Physical validity alone does not ensure that the robot does what the person did, so we also audited every physically valid run against its source video: 88.8\% reproduce the human's task (95.2\% from the head camera and 82.5\% from the room camera).
Most room-camera misses occur when the person leaves the frame or furniture hides the hands (\cref{sec:supp_tiers}).

\paragraph{Evaluation on native baseline data}
The same gap holds on the baselines' own benchmarks (\cref{tab:reenact}, bottom).
GRAIL passes geometric Kin.\ on 52.9\% of its released tabletop subset (where its RL tracker executes binary open/close hand presets on a tabletop box); tested directly as standalone references under $V_{\text{dyn}}$, however, none of the evaluated clips satisfy our ZMP, 80\% torque, and torque-limited multi-finger grasp-equilibrium checks (0.0\% Phys.), while V2D fails whole-body Kin.\ across the evaluated Challenge episodes.
\method compiles full 43-DoF hands, objects, and scene geometry from the specification, passing both Kin.\ and $V_{\text{dyn}}$ on 82.4\% of the same external videos (88.2\% on GRAIL, 76.5\% on V2D).

\subsection{What Makes Compiled Motion Feasible}
\label{sec:exp_ablation}

\begin{figure}[!htb]
  \centering
  \iflatexml
    \includegraphics[width=0.68\linewidth]{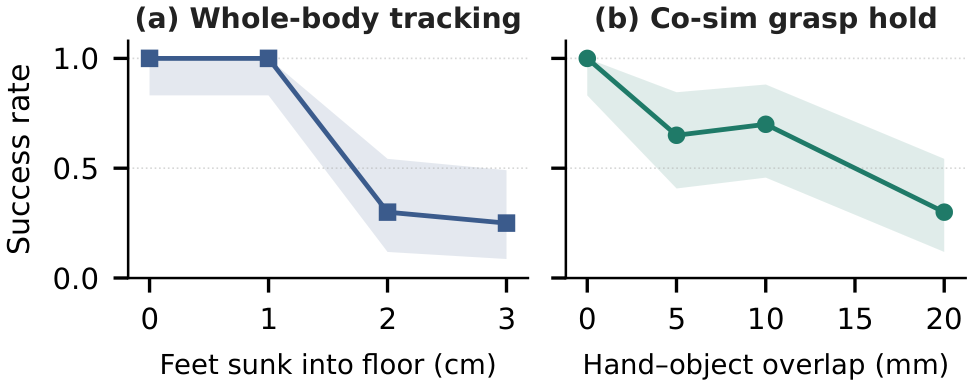}
  \else
    \includegraphics[width=0.64\linewidth]{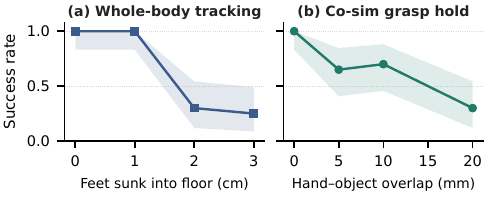}
  \fi
  \caption{\textbf{Impact of geometric overlap on execution} (20 verified pick-and-place/carry motions per point, 95\% CIs). (a) Whole-body tracking survival under SONIC~\cite{luo2025sonic} as feet sink into the floor. (b) Grasp retention in MuJoCo co-simulation under hand--object penetration.}
  \label{fig:overlap}
\end{figure}

Do centimeter-level penetrations actually break downstream execution, or can a learned whole-body tracker absorb them?
We first test execution sensitivity to controlled geometric overlap (\cref{fig:overlap}), then ablate the compiler on our 80-segment regression suite (\cref{tab:ablation}) and evaluate the agent's repair loop.

\paragraph{Sensitivity to geometric overlap}
Injecting controlled vertical foot offset into 20 verified trajectories tracked by SONIC~\cite{luo2025sonic} (\cref{fig:overlap}a) causes 0 failures at 1\,cm but terminates 14 of 20 rollouts early at 2\,cm.
Similarly, pushing an object 20\,mm into the hand (\cref{fig:overlap}b) reduces stable co-simulated grasps from 20/20 to 6/20.
Even centimeter-level overlaps---an order of magnitude smaller than the reconstruction errors in \cref{fig:compare}---substantially degrade tracking survival and grasp retention.

\begin{table}[!htb]
  \centering
  \caption{\textbf{Compiler ablations} on 80 regression segments.
  (a) Cumulative addition of the four balance components in \cref{sec:synthesis}; (b) local dynamic re-planning (\cref{sec:synthesis}).
  Kin./Dyn.: segments passing $V_{\text{kin}}$/$V_{\text{dyn}}$. ZMP fr.: frames with $<1$\,cm ZMP margin. CPU-min: mean compile + check time per segment.}
  \label{tab:ablation}
  \small
  \renewcommand{\arraystretch}{1.12}
  \setlength{\tabcolsep}{10pt}
  \begin{tabular}{@{}lcccc@{}}
    \toprule
    \sffamily\bfseries Configuration & \sffamily\bfseries Kin.\,$\uparrow$ & \sffamily\bfseries Dyn.\,$\uparrow$ & \sffamily\bfseries ZMP fr.\,$\downarrow$ & \sffamily\bfseries CPU-min\,$\downarrow$ \\
    \midrule
    \multicolumn{5}{@{}l}{\emph{(a) Balance model inside the compiler}} \\
    No balance shift                  & 79 & 22 & 7268 & 1.1 \\
    Point masses, finite diff.        & 80 & 28 & 3206 & 1.8 \\
    \quad + Savitzky--Golay deriv.    & 79 & 37 & 156  & 1.7 \\
    \quad + load-aware inverse dyn.   & 79 & 60 & 41   & 2.0 \\
    \quad + iterative refinement      & 80 & 73 & 21   & 2.2 \\
    \quad + cross-segment blending    & 80 & 74 & 20   & 2.0 \\
    \midrule
    \multicolumn{5}{@{}l}{\emph{(b) Local dynamic re-planning}} \\
    \ywrowhighlight
    \textbf{Full compiler + re-planning} & \textbf{80} & \textbf{78} & \textbf{22} & 3.4 \\
    Point masses + re-planning        & 80 & 28 & 3047 & 6.1 \\
    \bottomrule
  \end{tabular}
\end{table}

\paragraph{Physics-aligned balance and re-planning}
In \cref{tab:ablation}a, Savitzky--Golay smoothing suppresses single-frame acceleration spikes, cutting ZMP-violating frames from 3206 to 156.
Replacing point masses with load-aware floating-base inverse dynamics aligns the compiler's ZMP with MuJoCo verification (median difference 0.003\,mm) and delivers the largest jump in dynamic feasibility (37 to 60 segments), while iterative IK--ZMP refinement and cross-segment blending reach 74 of 80.
Local re-planning (\cref{tab:ablation}b) rescues four additional borderline segments at 1.7$\times$ CPU cost, reaching 78 of 80; applied atop point-mass balance, however, it retries 52 segments at 3.4$\times$ cost without rescuing any, indicating that bounded local retries do not make up for an inaccurate balance model.

\paragraph{Repair from check reports and segment chaining}
Structured reports let the agent fix what monocular parsing gets wrong: on head-camera clips, revising specifications from check reports raises kinematic validity from 62.5\% to 100\% and dynamic validity from 62.5\% to 87.5\% within three rounds, mostly by moving stances, raising support heights, or switching hands (\cref{tab:supp_rev}).
For long takes, chaining segments at event boundaries keeps every join exact, whereas compiling segments independently leaves pose jumps at 88.9\% of joins, and compiling a take as one trajectory lets a single fast transition fail half of the takes under $V_{\text{dyn}}$ (\cref{tab:supp_seg}).

\subsection{Two-Level Diversity and Label Fidelity}
\label{sec:exp_diversity}

\begin{figure}[htbp]
  \centering
  \iflatexml
    \includegraphics[width=\linewidth]{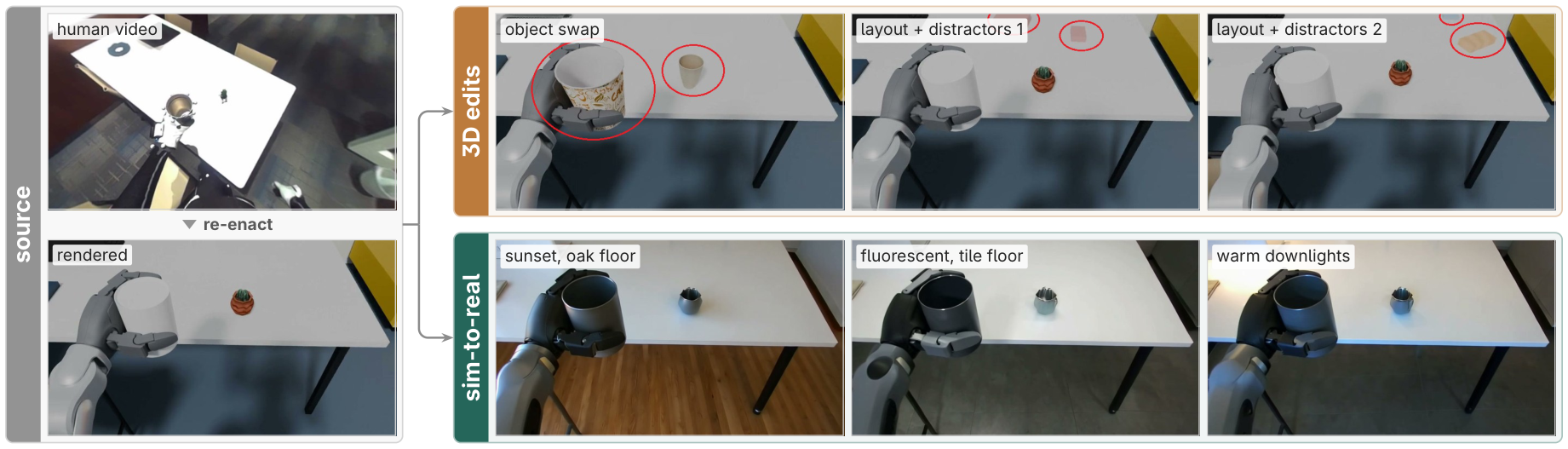}
  \else
    \resizebox{\linewidth}{!}{\input{sec/fig_diversity}}
  \fi
  \caption{\textbf{Label-preserving diversity at two levels} on one egocentric ACE~\cite{ace_data} task (carrying a cup to a dining table).
  Left: source human video and its re-enacted simulation render.
  Right: the two levels, applied independently to this re-enactment: re-verified 3D specification edits (circles mark swapped objects or shifted layouts and distractors) and depth-conditioned sim-to-real transfers of the render, whose hand and cup geometry stay anchored to the rendered depth, preserving alignment with 3D labels.}
  \label{fig:diversity}
\end{figure}

\Cref{fig:diversity} illustrates structural specification edits alongside depth-conditioned appearance transfers.
Because specification edits modify the 3D scene and re-run $\Comp$ and $\Ver$, every accepted variant carries exact labels from any camera (\cref{sec:augment}).
For appearance transfer, rendered labels stay valid only if $g$ preserves scene geometry (\cref{sec:grounding}).
Applying the same segmentation and monocular depth estimators to $O_{\text{sim}}$ and $O$ across transferred manipulation clips yields a median robot-arm mask IoU of 0.97 and a median scale-aligned depth relative error of 3.3\%.

\subsection{Closed-Loop VLA Policy Learning}
\label{sec:exp_policy}

We ask two questions with the humanoid VLA \psizero~\cite{wei2026psi0} in SIMPLE~\cite{simple_sim}: does re-enacting demonstration videos train a stronger policy than the demonstrations themselves, and can trajectories compiled from human videos alone train a closed-loop policy?

\paragraph{Re-enacted versus original demonstrations}
The released SIMPLE checkpoint of \psizero is trained on 1,483 demonstrations across 17 loco-manipulation tasks.
Giving $\Agent$ only head-camera RGB---never recorded commands---we compile each action timeline in the episode's scene and replace the 17-task training set with these re-enactments (executed through SIMPLE's command interface to obtain rollout labels; \cref{sec:supp_simple}).
All runs share one recipe and seed over all 680 evaluation episodes, alongside an \emph{edited replay} control that replays recorded commands in perturbed scenes.

\begin{table}[!htb]
  \centering
  \caption{\textbf{Re-enacted versus original demonstrations on SIMPLE}~\cite{simple_sim} (\psizero, all 17 tasks, 680 closed-loop episodes; success in \%, successes in parentheses). Continued runs train the released 20k-step checkpoint for 10k steps with one recipe and seed and differ only in training data. Re-running a fixed checkpoint changes its total by 3--12 episodes (\cref{sec:supp_simple}).}
  \label{tab:simple}
  \small
  \renewcommand{\arraystretch}{1.14}
  \setlength{\tabcolsep}{16pt}
  \begin{tabular}{@{}lcc@{}}
    \toprule
    \sffamily\bfseries Training data & \sffamily\bfseries Success\,(\%)\,$\uparrow$ & \sffamily\bfseries $\Delta$ vs.\ original \\
    \midrule
    \multicolumn{3}{@{}l}{\emph{Released checkpoint}} \\
    \quad 20k steps                      & 56.5 (384) & $-5.9$ \\
    \quad 30k steps                      & 55.3 (376) & $-7.1$ \\
    \midrule
    \multicolumn{3}{@{}l}{\emph{+10k steps from 20k, same recipe}} \\
    \quad Original demonstrations        & 62.4 (424) & $\phantom{+}0.0$ \\
    \quad Edited replay                  & 58.2 (396) & $-4.1$ \\
    \ywrowhighlight
    \quad \textbf{Re-enacted (\method)}  & \textbf{66.6 (453)} & $\mathbf{+4.3}$ \\
    \bottomrule
  \end{tabular}
\end{table}

Re-enacted data achieve 66.6\% (\cref{tab:simple}), $+4.3$ points above same-recipe original demonstrations and $+11.3$ points above the released 30k checkpoint, whereas edited replay drops to 58.2\%.
These gains exceed calibration noise (1 episode across seeds; 3--12 across rollout repeats, \cref{tab:supp_simple_noise}).
Compiled motions carry 7--95$\times$ lower waist-command jerk and lead or tie on 9 of 17 tasks (\cref{tab:supp_simple_main}); remaining drops trace to frozen normalization bounds and step limits (\cref{sec:supp_simple}).

\begin{table}[htbp]
  \centering
  \caption{\textbf{Multi-task comparison on the 16-task SIMPLE benchmark (\texttt{L0}--\texttt{L2}, \%).} The 16 tasks match all 17 SIMPLE tasks excluding \texttt{BendPickAndPlaceOnSofaMP}. \emph{Left}: multi-task baselines reported in SIMPLE~\cite{simple_sim} (App.~A.5, Table~8). \emph{Right}: our evaluation on the public SIMPLE benchmark over the identical 16 tasks and \texttt{L0}--\texttt{L2} splits, comparing the released \psizero checkpoints against \psizero continued on \method re-enactments (\cref{tab:simple}; all 17 tasks in \cref{tab:supp_simple_main}). $\Delta$ vs.\ \psizero gives the \texttt{L0}--\texttt{L2} average difference from each group's \psizero anchor (reported \psizero on the left; 30k-step \psizero on the right).}
  \label{tab:simple_16task}
  \footnotesize
  \renewcommand{\arraystretch}{1.10}
  \setlength{\tabcolsep}{6.0pt}
  \begin{tabular}{@{}l ccccc ccc@{}}
    \toprule
    & \multicolumn{5}{c}{\sffamily\bfseries Reported in SIMPLE~\cite{simple_sim}} & \multicolumn{3}{c}{\sffamily\bfseries Our evaluation on public SIMPLE} \\
    \cmidrule(lr){2-6}\cmidrule(lr){7-9}
    \sffamily\bfseries Difficulty / Metric & $\pi_{0.5}$ & GR00T N1.6 & Cosmos3-Nano~\cite{nvidia2026cosmos3} & DreamZero & \psizero~\cite{wei2026psi0} & \psizero (20k) & \psizero (30k) & \textbf{\psizero (\method)} \\
    \midrule
    Level 0 (L0)           & 40.6 & 60.0 & 59.1 & \textbf{64.4} & \textbf{64.4} & 61.2 & 56.2 & \textbf{73.1} \\
    Level 1 (L1)           & 28.8 & 55.6 & 55.3 & 58.1          & \textbf{59.7} & 62.5 & 63.1 & \textbf{69.4} \\
    Level 2 (L2)           & 30.6 & 42.2 & 45.6 & 46.9          & \textbf{48.8} & 61.2 & 59.4 & \textbf{63.8} \\
    \midrule
    \ywrowhighlight
    Avg (L0--L2)           & 33.3 & 52.6 & 53.3 & 56.5          & \textbf{57.6} & 61.7 & 59.6 & \textbf{68.8} \\
    $\Delta$ vs.\ \psizero & $-24.3$ & $-5.0$ & $-4.3$ & $-1.1$ & $0.0$         & $+2.1$ & $0.0$ & $\mathbf{+9.2}$ \\
    \bottomrule
  \end{tabular}
\end{table}

\paragraph{Comparison with published multi-task baselines}
On SIMPLE's 16-task \texttt{L0}--\texttt{L2} benchmark (\cref{tab:simple_16task}), \psizero already leads DreamZero, Cosmos3-Nano, GR00T N1.6, and $\pi_{0.5}$ by 1.1--24.3 points (57.6\% vs.\ 33.3\%--56.5\%).
Accounting for the evaluator update between SIMPLE's table and the public split (\psizero anchor: 59.6\% at 30k, 61.7\% at 20k), \method re-enactments lift \psizero to 68.8\% average (73.1\% L0, 69.4\% L1, 63.8\% L2), $+9.2$ points above 30k ($+7.1$ above 20k).

\paragraph{Zero-teleoperation post-training from human videos}
Finally, training \psizero solely on 500 \method trajectories (100 per task) compiled via 3D edits (\cref{sec:augment}) from anonymized human videos of five obstacle-constrained box-carrying tasks (\cref{sec:supp_policy}) reaches 86\% in-distribution success with paired egocentric and third-person views (vs.\ 48\% ego-only) and 55.0\% across 40 unseen shifted scenes per task, more than doubling egocentric-only supervision (23.5\%; \cref{tab:policy}).
The third-person view requires no extra planning or annotation and has no counterpart in monocular egocentric reconstruction.

\section{Limitations and Conclusion}
\label{sec:conclusion}
\enlargethispage{1.5\baselineskip}

\paragraph{Limitations}
First, task-level re-enactment sacrifices exact human trajectories, contact forces, and speed (1.5--3$\times$ slower), and is bounded by its eleven-primitive and asset libraries to rigid and articulated interactions rather than deformable objects or fine in-hand manipulation (\eg, folding or screwing).
Second, heavy occlusion or rapid egocentric camera motion can obscure workspace layout or subtle actions; together with unsupported postures such as sitting, this explains the 11.2\% of physically valid runs that miss part of the human's task (\cref{sec:exp_reenact}), and cheaper authoring tiers trade more of this fidelity for throughput (\cref{sec:supp_tiers}).
Third, both physical verification and closed-loop VLA rollouts run in rigid-body simulation with a kinematic gait and uncalibrated finger friction; real-robot deployment will require contact calibration and sim-to-real controller adaptation.

\paragraph{Conclusion}
We presented \method, a data engine that extracts a 3D task specification from human video and compiles it into physically feasible whole-body humanoid motion before rendering images and exact labels.
Aligning the compiler's balance loop with floating-base inverse dynamics yields high feasibility from uncalibrated first- or third-person RGB where 4D reconstruction fails, while 3D specification edits and depth-conditioned transfer provide multi-view demonstrations for closed-loop humanoid VLA training in simulation.
On a public benchmark, re-enactments of the demonstration videos train a better policy than the demonstrations themselves, suggesting that compiling motion from task semantics, rather than replaying or reconstructing it, is a sound basis for scaling humanoid data.

\iflatexml\else\phantomsection\addcontentsline{toc}{section}{LLM Usage Statement}\fi
\section*{LLM Usage Statement}
(i)~\emph{Method.} The coding agent of \method is Claude Opus 5.5, accessed through the Cursor editor; it writes task specifications from input videos and revises them from verification reports (\cref{sec:semantic,sec:synthesis,sec:impl}).
(ii)~\emph{Code.} The same agent helped write and debug the compiler and checks; the authors kept a change only after reviewing it and passing regression tests.
(iii)~\emph{Writing.} Claude Opus 5.5 and Gemini 4 Carbon were used for grammar and wording edits, table formatting, and consistency checks across sections.
(iv)~\emph{Figures.} All result images and 3D scene renders in the figures are outputs of \method or the baselines, or frames of the source videos, composed into vector diagrams by the authors (with layout scripts assisted by the same models for \cref{fig:supp_videos}).
The authors verified every experimental design, claim, numerical result, citation, and conclusion.

\bibliographystyle{unsrtnat}
\bibliography{main}

\begin{thebibliography}{46}
\providecommand{\natexlab}[1]{#1}
\providecommand{\url}[1]{\texttt{#1}}
\expandafter\ifx\csname urlstyle\endcsname\relax
  \providecommand{\doi}[1]{doi: #1}\else
  \providecommand{\doi}{doi: \begingroup \urlstyle{rm}\Url}\fi

\bibitem[Cao et~al.(2026{\natexlab{a}})Cao, Xie, Wen, Yao, Liu, Huang, Liao, Wang, et~al.]{ace_data}
Yukang Cao, Haozhe Xie, Beichen Wen, Runmao Yao, Yinghao Liu, Yue Huang, Zhichao Liao, Yunxiang Wang, et~al.
\newblock {ACE-Data-0: Human-Centric Ambient Capture as Embodied Data Engine}.
\newblock \emph{arXiv preprint arXiv:2607.28625}, 2026{\natexlab{a}}.

\bibitem[Allshire et~al.(2025)Allshire, Choi, Zhang, McAllister, Zhang, Kim, Darrell, Abbeel, et~al.]{allshire2025videomimic}
Arthur Allshire, Hongsuk Choi, Junyi Zhang, David McAllister, Anthony Zhang, Chung~Min Kim, Trevor Darrell, Pieter Abbeel, et~al.
\newblock {Visual Imitation Enables Contextual Humanoid Control}.
\newblock In \emph{CoRL}, 2025.

\bibitem[Wang et~al.(2026{\natexlab{a}})Wang, Ren, Morgan, Chen, Qian, Chanrungmaneekul, and Hang]{wang2026egoinfinity}
Gaotian Wang, Kejia Ren, Andrew Morgan, Yiting Chen, Howard~H. Qian, Podshara Chanrungmaneekul, and Kaiyu Hang.
\newblock {EgoInfinity: A Web-Scale 4D Hand-Object Interaction Data Engine for Any-View Robot Retargeting and Video-to-Action Robot Learning}.
\newblock \emph{arXiv preprint arXiv:2606.17385}, 2026{\natexlab{a}}.

\bibitem[Liu et~al.(2026)Liu, Cheng, Yin, Shin, Cueva, Yang, Chen, Zhang, and Xu]{liu2026egoengine}
Yangcen Liu, Shuo Cheng, Xinchen Yin, Woo~Chul Shin, Alfred Cueva, Yiran Yang, Zhenyang Chen, Chuye Zhang, and Danfei Xu.
\newblock {EgoEngine: From Egocentric Human Videos to High-Fidelity Dexterous Robot Demonstrations}.
\newblock In \emph{CoRL}, 2026.

\bibitem[Cao et~al.(2026{\natexlab{b}})Cao, Xie, Hong, Zhuo, Chen, Pan, and Liu]{cao2026hsimul3r}
Yukang Cao, Haozhe Xie, Fangzhou Hong, Long Zhuo, Zhaoxi Chen, Liang Pan, and Ziwei Liu.
\newblock {HSImul3R: Physics-in-the-Loop Reconstruction of Simulation-Ready Human-Scene Interactions}.
\newblock In \emph{ECCV}, 2026{\natexlab{b}}.

\bibitem[{NVIDIA}(2026{\natexlab{a}})]{v2d}
{NVIDIA}.
\newblock {Video to Data (V2D)}.
\newblock GitHub repository \texttt{nvidia-isaac/video\_to\_data}, 2026{\natexlab{a}}.
\newblock Commit 9cad120d.

\bibitem[Jang et~al.(2025)Jang, Ye, Lin, Xiang, Bjorck, Fang, Hu, Huang, et~al.]{jang2025dreamgen}
Joel Jang, Seonghyeon Ye, Zongyu Lin, Jiannan Xiang, Johan Bjorck, Yu~Fang, Fengyuan Hu, Spencer Huang, et~al.
\newblock {DreamGen: Unlocking Generalization in Robot Learning through Video World Models}.
\newblock In \emph{CoRL}, 2025.

\bibitem[Xie et~al.(2026)Xie, Zhang, Park, Wang, Wen, Li, Li, Ben, et~al.]{xie2026grail}
Tianyi Xie, Haotian Zhang, Jinhyung Park, Zi~Wang, Bowen Wen, Jiefeng Li, Xueting Li, Qingwei Ben, et~al.
\newblock {GRAIL: Generating Humanoid Loco-Manipulation from World Models}.
\newblock In \emph{CoRL}, 2026.

\bibitem[Shen et~al.(2026)Shen, You, Liu, Zheng, Zha, Yamazaki, Zhang, Huang, et~al.]{shen2026embodiedswe}
Zeyu Shen, Haoxiang You, Yilang Liu, Zhicheng Zheng, Lihan Zha, Kashu Yamazaki, Mingtong Zhang, Suning Huang, et~al.
\newblock {EmbodiedSWE: Coding Agents for Long Horizon Dexterous Robotics}.
\newblock \emph{arXiv preprint arXiv:2609.27308}, 2026.

\bibitem[Li et~al.(2026)Li, Ren, Ma, Qing, Fang, He, Guo, Wu, et~al.]{li2026videococo}
Haodong Li, Tianfei Ren, Xiaoxiao Ma, Chunmei Qing, Zhen Fang, Sipeng He, Ziyu Guo, Haoyu Wu, et~al.
\newblock {VideoCoCo: Code-as-CoT for Physically-Consistent Video Generation via an Agentic Dual-Engine System}.
\newblock \emph{arXiv preprint arXiv:2607.27380}, 2026.

\bibitem[Tang et~al.(2026)Tang, Zhang, Yang, Yan, Zhou, Mao, Han, Cao, et~al.]{tang2026video2world}
Jinzhou Tang, Zijun Zhang, Jing Yang, Yuchen Yan, Kun Zhou, Lingjun Mao, Ruobing Han, Jinglin Cao, et~al.
\newblock {Video2World: Benchmarking Coding Agents for Interactive World Modeling from Embodied Videos}.
\newblock \emph{arXiv preprint arXiv:2610.04432}, 2026.

\bibitem[Wei et~al.(2026{\natexlab{a}})Wei, Ni, Liu, Zhao, Ye, Jing, Xia, Liu, et~al.]{simple_sim}
Songlin Wei, Zhenhao Ni, Jie Liu, Zhenyu Zhao, Junjie Ye, Hongyi Jing, Junkai Xia, Xiawei Liu, et~al.
\newblock {SIMPLE: Simulation-Based Policy Learning and Evaluation for Humanoid Loco-manipulation}.
\newblock In \emph{CoRL}, 2026{\natexlab{a}}.

\bibitem[Wei et~al.(2026{\natexlab{b}})Wei, Jing, Li, Zhao, Mao, Ni, He, Liu, et~al.]{wei2026psi0}
Songlin Wei, Hongyi Jing, Boqian Li, Zhenyu Zhao, Jiageng Mao, Zhenhao Ni, Sicheng He, Jie Liu, et~al.
\newblock {$\Psi_0$: An Open Foundation Model Towards Universal Humanoid Loco-Manipulation}.
\newblock In \emph{RSS}, 2026{\natexlab{b}}.

\bibitem[Ye et~al.(2025)Ye, Liu, Ding, Gao, Rybkin, and Abbeel]{ye2025video2policy}
Weirui Ye, Fangchen Liu, Zheng Ding, Yang Gao, Oleh Rybkin, and Pieter Abbeel.
\newblock {Video2Policy: Scaling up Manipulation Tasks in Simulation through Internet Videos}.
\newblock \emph{arXiv preprint arXiv:2502.09886}, 2025.

\bibitem[Qin et~al.(2026)Qin, Wang, Yang, Long, Zhang, Wang, Ye, Zhang, et~al.]{qin2026lucida}
Minghan Qin, Yuang Wang, Xiuyu Yang, Yushi Long, Yujian Zhang, Ruihuan Wang, Kai Ye, Yangang Zhang, et~al.
\newblock {Lucida: Parse, Generate, and Place for Composable Real-to-Sim Scene Modeling}.
\newblock \emph{arXiv preprint arXiv:2608.30821}, 2026.

\bibitem[Yi et~al.(2025)Yi, Ye, Zheng, Li, M{\"u}ller, Pavlakos, Ma, Malik, and Kanazawa]{yi2025egoallo}
Brent Yi, Vickie Ye, Maya Zheng, Yunqi Li, Lea M{\"u}ller, Georgios Pavlakos, Yi~Ma, Jitendra Malik, and Angjoo Kanazawa.
\newblock {Estimating Body and Hand Motion in an Ego-sensed World}.
\newblock In \emph{CVPR}, 2025.

\bibitem[Shi et~al.(2026)Shi, Peng, Chen, Jiang, Li, Luo, Huang, Li, and Chen]{shi2026egohumanoid}
Modi Shi, Shijia Peng, Jin Chen, Haoran Jiang, Tianyu Li, Ping Luo, Di~Huang, Hongyang Li, and Li~Chen.
\newblock {EgoHumanoid: Unlocking In-the-Wild Loco-Manipulation with Robot-Free Egocentric Demonstration}.
\newblock In \emph{RSS}, 2026.

\bibitem[Chen et~al.(2026)Chen, Jiang, Xu, Shi, Peng, Chen, Li, Xu, et~al.]{chen2026egohumanoidv2}
Jin Chen, Yiming Jiang, Chongyang Xu, Modi Shi, Shijia Peng, Li~Chen, Tianyu Li, Mu~Xu, et~al.
\newblock {EgoHumanoid-V2: Human-to-Humanoid Transfer of Coordinated Whole-Body Skills for Loco-Manipulation}.
\newblock \emph{arXiv preprint arXiv:2609.37181}, 2026.

\bibitem[Wang et~al.(2026{\natexlab{b}})Wang, Shao, Mao, Chen, Wang, Wu, and Mu]{wang2026egomatrix}
Ziheng Wang, Yanming Shao, Ting Mao, Kaihan Chen, Yiqun Wang, Xuanye Wu, and Yao Mu.
\newblock {EgoMatrix: Physically Faithful Dexterous Robot Demonstrations from Egocentric Human Videos}.
\newblock \emph{arXiv preprint arXiv:2610.18822}, 2026{\natexlab{b}}.

\bibitem[Choi et~al.(2026)Choi, Ye, Bui, Shrivastava, Ryu, Tirumala, Wulfmeier, and Mehr]{choi2026hugo}
Seoyeon Choi, Shizhao Ye, Nicholas Bui, Aayushi Shrivastava, Kanghyun Ryu, Dhruva Tirumala, Markus Wulfmeier, and Negar Mehr.
\newblock {HuGo: LLMs as Whole-Body Policy Code Designers for Humanoid Loco-Manipulation}.
\newblock \emph{arXiv preprint arXiv:2609.30594}, 2026.

\bibitem[Jing et~al.(2025)Jing, Yang, Ao, Xiao, Jiang, and Bai]{jing2025humanoidgen}
Zhi Jing, Siyuan Yang, Jicong Ao, Ting Xiao, Yu-Gang Jiang, and Chenjia Bai.
\newblock {HumanoidGen: Data Generation for Bimanual Dexterous Manipulation via LLM Reasoning}.
\newblock In \emph{NeurIPS}, 2025.

\bibitem[Wang et~al.(2026{\natexlab{c}})Wang, Li, Fei-Fei, Wu, and Huang]{wang2026dexagent}
Youhui Wang, Yunzhu Li, Li~Fei-Fei, Jiajun Wu, and Huang Huang.
\newblock {DexAgent: An Agentic Human2Sim2Robot Framework for Dexterous Manipulation with Self-Evolving Tool Library}.
\newblock \emph{arXiv preprint arXiv:2609.35318}, 2026{\natexlab{c}}.

\bibitem[Yin et~al.(2026)Yin, Huang, Yang, Wang, Zhao, Xu, Sun, Hou, et~al.]{yin2026geniesim}
Chenghao Yin, Da~Huang, Di~Yang, Jichao Wang, Nanshu Zhao, Chen Xu, Wenjun Sun, Linjie Hou, et~al.
\newblock {Genie Sim 3.0: A High-Fidelity Comprehensive Simulation Platform for Humanoid Robot}.
\newblock \emph{arXiv preprint arXiv:2601.02078}, 2026.

\bibitem[Dai et~al.(2024)Dai, Wong, Jiang, Wang, Gokmen, Zhang, Wu, and Fei-Fei]{dai2024acdc}
Tianyuan Dai, Josiah Wong, Yunfan Jiang, Chen Wang, Cem Gokmen, Ruohan Zhang, Jiajun Wu, and Li~Fei-Fei.
\newblock {Automated Creation of Digital Cousins for Robust Policy Learning}.
\newblock In \emph{CoRL}, 2024.

\bibitem[Lin et~al.(2026)Lin, Mandlekar, Garrett, Chernyadev, Fang, Ding, Xie, Tran, et~al.]{lin2026humanoidmimicgen}
Kevin Lin, Ajay Mandlekar, Caelan~Reed Garrett, Nikita Chernyadev, Yu~Fang, Runyu Ding, Yuqi Xie, Justin Tran, et~al.
\newblock {HumanoidMimicGen: Data Generation for Loco-Manipulation via Whole-Body Planning}.
\newblock In \emph{CoRL}, 2026.

\bibitem[Vukobratovi{\'c} and Borovac(2004)]{vukobratovic2004zmp}
Miomir Vukobratovi{\'c} and Branislav Borovac.
\newblock {Zero-Moment Point -- Thirty Five Years of Its Life}.
\newblock \emph{International Journal of Humanoid Robotics}, 1\penalty0 (1):\penalty0 157--173, 2004.

\bibitem[Featherstone(2008)]{featherstone2008rbda}
Roy Featherstone.
\newblock \emph{Rigid Body Dynamics Algorithms}.
\newblock Springer, 2008.

\bibitem[Todorov et~al.(2012)Todorov, Erez, and Tassa]{todorov2012mujoco}
Emanuel Todorov, Tom Erez, and Yuval Tassa.
\newblock {MuJoCo: A Physics Engine for Model-Based Control}.
\newblock In \emph{IROS}, 2012.

\bibitem[Luo et~al.(2026)Luo, Yuan, Wang, Li, Casta{\~n}eda, Chen, Cao, Li, et~al.]{luo2025sonic}
Zhengyi Luo, Ye~Yuan, Tingwu Wang, Chenran Li, Fernando Casta{\~n}eda, Sirui Chen, Zi-Ang Cao, Jiefeng Li, et~al.
\newblock {SONIC: Supersizing Motion Tracking for Natural Humanoid Whole-Body Control}.
\newblock \emph{Science Robotics}, 11\penalty0 (117):\penalty0 eaed4592, 2026.

\bibitem[{NVIDIA}(2025{\natexlab{a}})]{nvidia2025cosmostransfer1}
{NVIDIA}.
\newblock {Cosmos-Transfer1: Conditional World Generation with Adaptive Multimodal Control}.
\newblock \emph{arXiv preprint arXiv:2503.14492}, 2025{\natexlab{a}}.

\bibitem[{NVIDIA}(2025{\natexlab{b}})]{nvidia2025cosmos25}
{NVIDIA}.
\newblock {World Simulation with Video Foundation Models for Physical AI}.
\newblock \emph{arXiv preprint arXiv:2511.00062}, 2025{\natexlab{b}}.

\bibitem[{NVIDIA}(2026{\natexlab{b}})]{nvidia2026cosmos3}
{NVIDIA}.
\newblock {Cosmos 3: Omnimodal World Models for Physical AI}.
\newblock \emph{arXiv preprint arXiv:2606.02800}, 2026{\natexlab{b}}.

\bibitem[{Unitree Robotics}(2025)]{unitree_g1dex3}
{Unitree Robotics}.
\newblock {G1 Dex3-1 Teleoperation Datasets in LeRobot Format}.
\newblock Hugging Face dataset collection \texttt{unitreerobotics}, 2025.

\bibitem[Savitzky and Golay(1964)]{savitzky1964smoothing}
Abraham Savitzky and Marcel J.~E. Golay.
\newblock {Smoothing and Differentiation of Data by Simplified Least Squares Procedures}.
\newblock \emph{Analytical Chemistry}, 36\penalty0 (8):\penalty0 1627--1639, 1964.

\bibitem[Carpentier et~al.(2019)Carpentier, Saurel, Buondonno, Mirabel, Lamiraux, Stasse, and Mansard]{carpentier2019pinocchio}
Justin Carpentier, Guilhem Saurel, Gabriele Buondonno, Joseph Mirabel, Florent Lamiraux, Olivier Stasse, and Nicolas Mansard.
\newblock {The Pinocchio C++ Library: A Fast and Flexible Implementation of Rigid Body Dynamics Algorithms and Their Analytical Derivatives}.
\newblock In \emph{IEEE/SICE SII}, 2019.

\bibitem[Liu et~al.(2024)Liu, Zeng, Ren, Li, Zhang, Yang, Jiang, Li, et~al.]{liu2024groundingdino}
Shilong Liu, Zhaoyang Zeng, Tianhe Ren, Feng Li, Hao Zhang, Jie Yang, Qing Jiang, Chunyuan Li, et~al.
\newblock {Grounding DINO: Marrying DINO with Grounded Pre-Training for Open-Set Object Detection}.
\newblock In \emph{ECCV}, 2024.

\bibitem[Ravi et~al.(2025)Ravi, Gabeur, Hu, Hu, Ryali, Ma, Khedr, R{\"a}dle, et~al.]{ravi2024sam2}
Nikhila Ravi, Valentin Gabeur, Yuan-Ting Hu, Ronghang Hu, Chaitanya Ryali, Tengyu Ma, Haitham Khedr, Roman R{\"a}dle, et~al.
\newblock {SAM 2: Segment Anything in Images and Videos}.
\newblock In \emph{ICLR}, 2025.

\bibitem[Chen et~al.(2025)Chen, Guo, Zhu, Zhang, Huang, Feng, and Kang]{chen2025videodepthanything}
Sili Chen, Hengkai Guo, Shengnan Zhu, Feihu Zhang, Zilong Huang, Jiashi Feng, and Bingyi Kang.
\newblock {Video Depth Anything: Consistent Depth Estimation for Super-Long Videos}.
\newblock In \emph{CVPR}, 2025.

\bibitem[{Unitree Robotics}(2026)]{unitree_ros}
{Unitree Robotics}.
\newblock {unitree\_ros: G1 and Dex3-1 Robot Descriptions (URDF and MJCF)}.
\newblock GitHub repository \texttt{unitreerobotics/\allowbreak unitree\_ros}, 2026.
\newblock Snapshots 3ae893d and 725b59b.

\bibitem[Downs et~al.(2022)Downs, Francis, Koenig, Kinman, Hickman, Reymann, McHugh, and Vanhoucke]{downs2022gso}
Laura Downs, Anthony Francis, Nate Koenig, Brandon Kinman, Ryan Hickman, Krista Reymann, Thomas~B. McHugh, and Vincent Vanhoucke.
\newblock {Google Scanned Objects: A High-Quality Dataset of 3D Scanned Household Items}.
\newblock In \emph{ICRA}, 2022.

\bibitem[Calli et~al.(2015)Calli, Singh, Walsman, Srinivasa, Abbeel, and Dollar]{calli2015ycb}
Berk Calli, Arjun Singh, Aaron Walsman, Siddhartha Srinivasa, Pieter Abbeel, and Aaron~M. Dollar.
\newblock {The YCB Object and Model Set: Towards Common Benchmarks for Manipulation Research}.
\newblock In \emph{ICAR}, 2015.

\bibitem[Deitke et~al.(2023)Deitke, Schwenk, Salvador, Weihs, Michel, VanderBilt, Schmidt, Ehsani, et~al.]{deitke2023objaverse}
Matt Deitke, Dustin Schwenk, Jordi Salvador, Luca Weihs, Oscar Michel, Eli VanderBilt, Ludwig Schmidt, Kiana Ehsani, et~al.
\newblock {Objaverse: A Universe of Annotated 3D Objects}.
\newblock In \emph{CVPR}, 2023.

\bibitem[{Blender Online Community}(2024)]{blender42}
{Blender Online Community}.
\newblock {Blender -- A 3D Modelling and Rendering Package, version 4.2}.
\newblock Blender Foundation open-source release, 2024.

\bibitem[Mittal et~al.(2023)Mittal, Yu, Yu, Liu, Rudin, Hoeller, Yuan, Singh, et~al.]{mittal2023orbit}
Mayank Mittal, Calvin Yu, Qinxi Yu, Jingzhou Liu, Nikita Rudin, David Hoeller, Jia~Lin Yuan, Ritvik Singh, et~al.
\newblock {Orbit: A Unified Simulation Framework for Interactive Robot Learning Environments}.
\newblock \emph{IEEE Robotics and Automation Letters}, 8\penalty0 (6):\penalty0 3740--3747, 2023.

\bibitem[{NVIDIA}(2026{\natexlab{c}})]{nvidia2026cosmossim}
{NVIDIA}.
\newblock {Interactive World Simulation with Cosmos for Physical AI}.
\newblock \emph{arXiv preprint arXiv:2611.06627}, 2026{\natexlab{c}}.

\bibitem[{NVIDIA}(2026{\natexlab{d}})]{v2d_challenge}
{NVIDIA}.
\newblock {Video to Data (V2D) Challenge Dataset}.
\newblock Hugging Face dataset \texttt{nvidia/video\_to\_data\_challenge}, 2026{\natexlab{d}}.
\newblock Revision 5f68335f.

\end{thebibliography}

\beginappendix
% Supplementary floats and equations are numbered S1, S2, ... so that they never share a number with the main paper's.
\setcounter{figure}{0}\setcounter{table}{0}\setcounter{equation}{0}
\renewcommand{\thefigure}{S\arabic{figure}}\renewcommand{\theHfigure}{S\arabic{figure}}
\renewcommand{\thetable}{S\arabic{table}}\renewcommand{\theHtable}{S\arabic{table}}
\renewcommand{\theequation}{S\arabic{equation}}\renewcommand{\theHequation}{S\arabic{equation}}

\ifdefined\arxivmode
\begin{figure}[!htb]
  \centering
  \iflatexml
    \includegraphics[width=\linewidth]{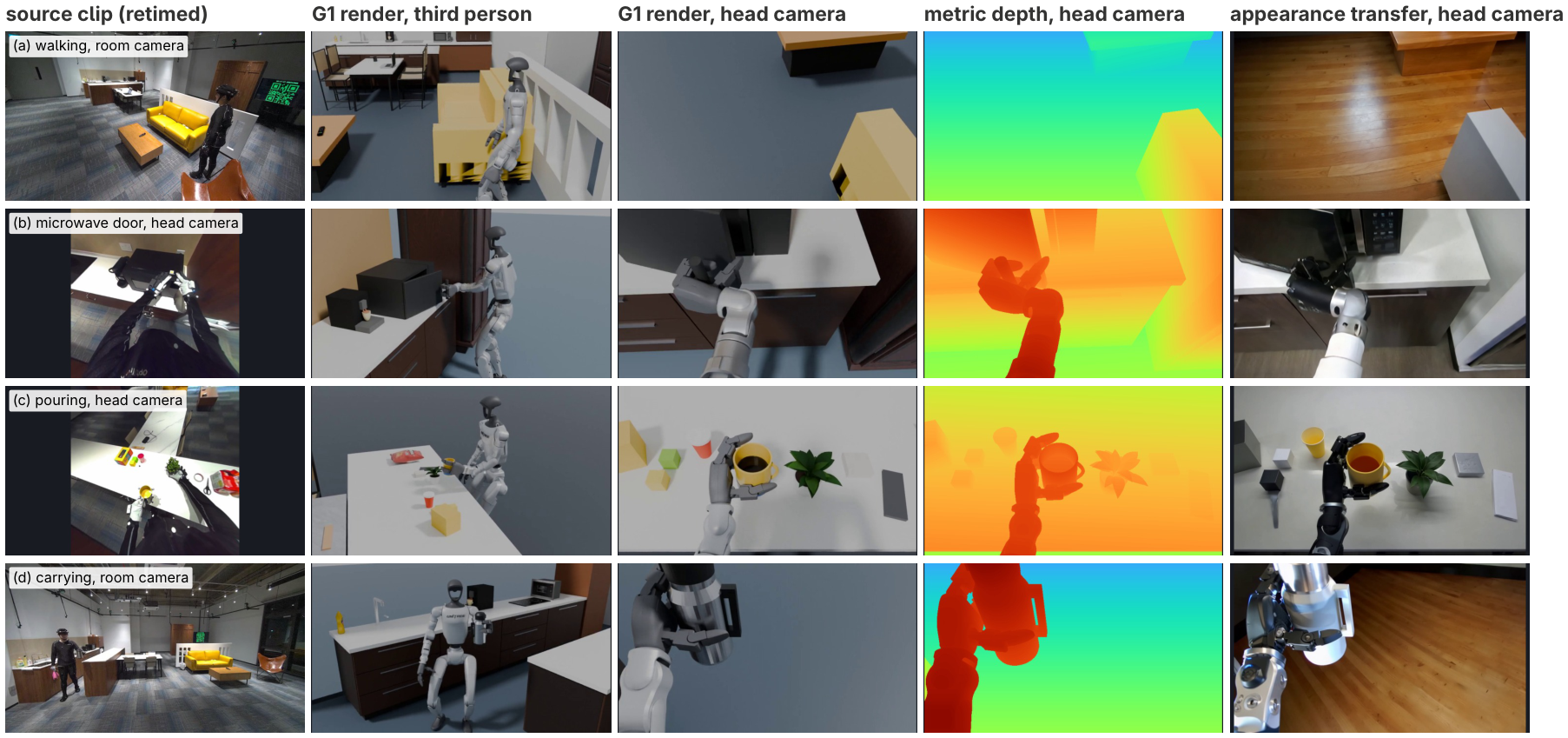}
  \else
    \resizebox{0.98\linewidth}{!}{\input{sec/X_suppl_fig_videos}}
  \fi
  \caption{\textbf{Qualitative re-enactments across all four ACE~\cite{ace_data} activity categories} (one synchronized robot-time frame per row). From left to right: source human clip retimed to the robot, synchronized G1 third-person and head-camera renders, metric head-camera depth (log scale, 0.25--5\,m; red is near), and depth-conditioned appearance transfer of the head-camera render. Source inputs come from the room camera in (a, d) and from the head camera in (b, c); each view is compiled independently with no shared specification, assets, or 3D priors.}
  \label{fig:supp_videos}
\end{figure}
\else
\appendix
\crefname{subsection}{Sec.}{Secs.}
\Crefname{subsection}{Section}{Sections}
\crefname{subappendix}{Sec.}{Secs.}
\Crefname{subappendix}{Section}{Sections}
\setcounter{dbltopnumber}{1}
\setcounter{topnumber}{1}
\clearpage
\setcounter{page}{1}
\twocolumn[{%
  \centering
  {\Large\textbf{\thetitle}\par}
  \vspace{0.3em}
  {\Large Supplementary Material\par}
  \vspace{0.55em}
  \captionsetup{type=figure}
  \resizebox{0.96\textwidth}{!}{\input{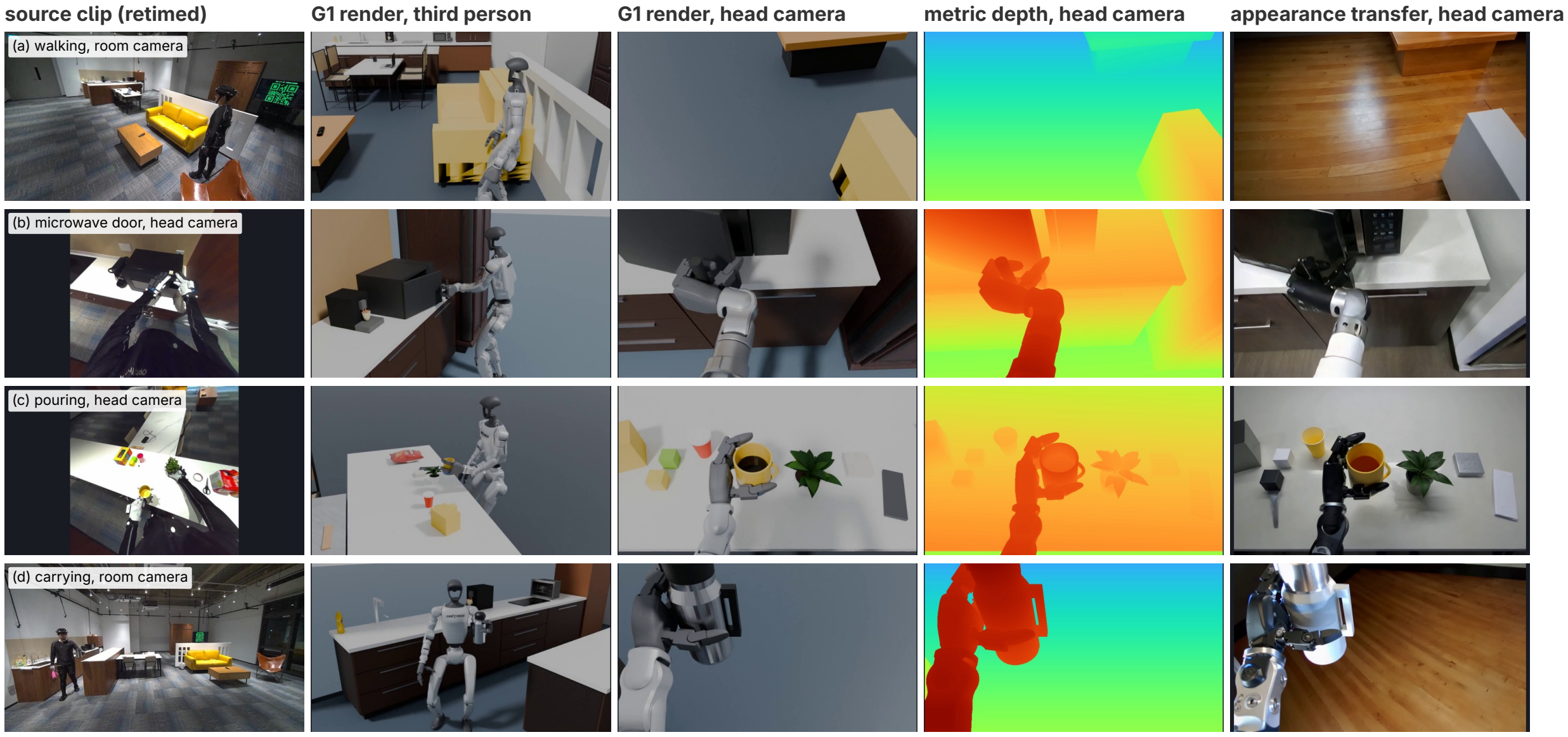}}
  \vspace{-0.45em}
  \captionof{figure}{\textbf{Qualitative re-enactments across all four ACE~\cite{ace_data} activity categories} (one synchronized robot-time frame per row). From left to right: source human clip retimed to the robot, synchronized G1 third-person and head-camera renders, metric head-camera depth (log scale, 0.25--5\,m; red is near), and depth-conditioned appearance transfer of the head-camera render. Source inputs come from the room camera in (a, d) and from the head camera in (b, c); each view is compiled independently with no shared specification, assets, or 3D priors.}
  \label{fig:supp_videos}
  \vspace{0.55em}
}]
\suppressfloats[t]
\fi

\noindent
\textbf{Overview.}
\ifdefined\arxivmode This appendix\else This supplementary material\fi{} contains four sections.
\Cref{sec:supp_qual} shows qualitative re-enactments across all four ACE activity categories (\cref{fig:supp_videos}).
\Cref{sec:supp_vla} expands on the closed-loop VLA experiments in \cref{sec:exp_policy}, covering full-dataset replacement on the 17-task SIMPLE benchmark (\cref{sec:supp_simple}) and details of the multi-view human-video protocol (\cref{sec:supp_policy}).
\Cref{sec:supp_analysis} reports per-category and held-out breakdowns, repair and segmentation ablations (\cref{sec:supp_ablation}), semantic compliance tiers and authoring cost (\cref{sec:supp_tiers}), and post-transfer filtering (\cref{sec:supp_region}).
\Cref{sec:supp_method_ref} documents the specification schema (\cref{sec:supp_spec}), verification thresholds (\cref{sec:supp_checks}), and compiler and rendering details (\cref{sec:supp_compiler}).

\section{Additional Qualitative Results}
\label{sec:supp_qual}

\Cref{fig:supp_videos} shows one re-enactment from each ACE~\cite{ace_data} activity category evaluated in \cref{sec:exp_reenact}: walking, pushing and articulated doors/drawers, pick-and-place, and carrying.
Each event is parsed and compiled independently from a single uncalibrated RGB clip, without sharing specifications, assets, or 3D priors across views. Room-camera inputs (rows a and d) therefore produce synthesized egocentric RGB-D views, while head-camera inputs (rows b and c) instantiate a full 3D workspace that supports third-person rendering.
For visual comparison, the source video is retimed using the specification's per-action time map so human task phases align with the robot's slower execution. In the rightmost column, depth-conditioned appearance transfer (\cref{sec:grounding}) alters lighting and textures while depth conditioning anchors foreground silhouettes, keeping the inherited 3D annotations aligned.

% Declare the first flagship SIMPLE table* on Page 1 so LaTeX places it at the very top of Page 2!
\ifdefined\arxivmode\else
\begin{table*}[t]
  \centering
  \caption{\textbf{Multi-task comparison on 16 SIMPLE tasks (\texttt{L0}--\texttt{L2}, \%)}, excluding \texttt{BendPickAndPlaceOnSofaMP} to match the published 16-task split. \emph{Left}: baselines reported in SIMPLE~\cite{simple_sim} (App.~A.5, Table~8) under its earlier evaluator. \emph{Right}: our evaluation on the same 16 tasks using the public benchmark, comparing the released \psizero checkpoints against \psizero continued on \method trajectories (\emph{Re-enacted}; \cref{tab:supp_simple_main}). Because the two sides use different evaluators, $\Delta$ vs.\ \psizero is computed within each group only (reported \psizero on the left; released 30k \psizero on the right) and should not be compared across groups.}
  \label{tab:supp_simple_16task}
  \vspace{-0.3em}
  \footnotesize
  \setlength{\tabcolsep}{8.4pt}
  \begin{tabular}{@{}l ccccc ccc@{}}
    \toprule
    & \multicolumn{5}{c}{Reported in SIMPLE~\cite{simple_sim}} & \multicolumn{3}{c}{Our evaluation on public SIMPLE} \\
    \cmidrule(lr){2-6}\cmidrule(lr){7-9}
    Difficulty / Metric & $\pi_{0.5}$ & GR00T N1.6 & Cosmos3-Nano~\cite{nvidia2026cosmos3} & DreamZero & \psizero~\cite{wei2026psi0} & \psizero (20k) & \psizero (30k) & \textbf{\psizero (\method)} \\
    \midrule
    Level 0 (L0)           & 40.6 & 60.0 & 59.1 & \textbf{64.4} & \textbf{64.4} & 61.2 & 56.2 & \textbf{73.1} \\
    Level 1 (L1)           & 28.8 & 55.6 & 55.3 & 58.1          & \textbf{59.7} & 62.5 & 63.1 & \textbf{69.4} \\
    Level 2 (L2)           & 30.6 & 42.2 & 45.6 & 46.9          & \textbf{48.8} & 61.2 & 59.4 & \textbf{63.8} \\
    \midrule
    Avg (L0--L2)           & 33.3 & 52.6 & 53.3 & 56.5          & \textbf{57.6} & 61.7 & 59.6 & \textbf{68.8} \\
    $\Delta$ vs.\ \psizero & $-24.3$ & $-5.0$ & $-4.3$ & $-1.1$ & $0.0$         & $+2.1$ & $0.0$ & $\mathbf{+9.2}$ \\
    \bottomrule
  \end{tabular}
\end{table*}
\fi

\ifdefined\arxivmode\clearpage\fi
\section{Closed-Loop Humanoid VLA Experiments}
\label{sec:supp_vla}
\suppressfloats[t]

% SIMPLE benchmark experiments (official learning-rate tail).

\subsection{Benchmark-Scale Replacement on 17-Task SIMPLE}
\label{sec:supp_simple}

\ifdefined\arxivmode
This subsection details the 17-task SIMPLE~\cite{simple_sim} evaluation summarized in \cref{sec:exp_policy,tab:simple,tab:simple_16task}, where we replace SIMPLE's original demonstrations with generated trajectories, continue training from the released \psizero~\cite{wei2026psi0} checkpoint, and evaluate across the full suite.
Compared with the multi-view human-video setting in \cref{sec:supp_policy}, this benchmark differs in three ways:
\else
While \cref{sec:exp_policy} tests zero-teleoperation post-training from human videos on five box-carrying scenarios, here we evaluate full-dataset replacement on SIMPLE's standard 17-task benchmark~\cite{simple_sim}. Starting from the released \psizero~\cite{wei2026psi0} checkpoint, we replace SIMPLE's original training demonstrations with generated trajectories, continue training, and evaluate closed-loop performance across all 17 tasks.
Three differences from \cref{sec:exp_policy} should be noted when interpreting the results:
\fi
(i)~the source videos are head-camera recordings of SIMPLE's robot demonstrations compiled inside each episode's benchmark scene, rather than human videos with estimated room layouts;
(ii)~because SIMPLE executes locomotion through its decoupled lower-body command interface rather than tracking a kinematic gait (\cref{sec:synthesis,sec:conclusion}), compiled motions are rolled out in closed loop and the hand, arm, waist, pelvis-height, and base-velocity commands from successful rollouts serve as action labels; and
(iii)~matching the released checkpoint, the policy takes only a single head-camera RGB view.

\begin{table}[!h]
  \centering
  \caption{\textbf{Full-dataset replacement on the 17-task SIMPLE benchmark.} Each task row reports successes out of 40 episodes pooled over \texttt{L0}--\texttt{L2} and \texttt{hard}; the bottom rows summarize all 680 episodes. Every continued run replaces SIMPLE's original training set with the listed dataset and trains the released 20k-step \psizero checkpoint for 10k additional steps under identical hyperparameters and random seed. \emph{Paired} matches the edited scenes of \emph{Edited replay} one-to-one, and \emph{filtered} retains only the paired subset whose actions stay within the normalization bounds. Bold marks the best continued run(s) per row; per-task differences within $\pm 8$ episodes fall within evaluation noise. $\Delta_{30\text{k}}$ and $\Delta_{\text{orig}}$ report total episode gains over the released 30k checkpoint and \emph{Original} (424/680; repeat mean 418/680, \cref{tab:supp_simple_noise}).}
  \label{tab:supp_simple_main}
  \footnotesize
  \renewcommand{\arraystretch}{1.12}
  \setlength{\tabcolsep}{4.8pt}
  \begin{tabular}{@{}l cc ccccc@{}}
    \toprule
    & \multicolumn{2}{c}{\sffamily\bfseries Released} & \multicolumn{5}{c}{\sffamily\bfseries Continued training (+10k steps from 20k)} \\
    \cmidrule(lr){2-3}\cmidrule(lr){4-8}
    \sffamily\bfseries Task / Summary & 20k & 30k & Original & Edited replay & Compiled, paired & Compiled, filtered & \textbf{Re-enacted} \\
    \midrule
    BendHandoverTeleop                  & 29 & 34 & \textbf{33} & 30 & 26 & 30 & 31 \\
    BendPickAndPlaceOnSofaMP            & 10 & 4  & 15 & 12 & 19 & 23 & \textbf{29} \\
    BendPickAndPlaceTeleop              & 24 & 22 & 24 & 24 & 23 & 25 & \textbf{26} \\
    BendPickMP                          & 23 & 10 & \textbf{37} & 31 & 31 & \textbf{37} & 34 \\
    BendPickTeleop                      & 33 & 32 & \textbf{35} & 33 & \textbf{35} & 34 & 32 \\
    CloseDoorTeleop                     & 38 & 39 & \textbf{40} & 39 & 39 & 39 & \textbf{40} \\
    HandoverTeleop                      & 35 & 35 & 34 & 33 & 38 & \textbf{39} & \textbf{39} \\
    LocomotionPickBetweenTablesTeleop   & 25 & 12 & \textbf{27} & 19 & 0  & 19 & 3  \\
    OpenFaucetTeleop                    & 22 & 28 & 28 & 24 & 33 & 28 & \textbf{36} \\
    OpenOvenTeleop                      & 27 & 33 & 22 & 30 & 29 & \textbf{35} & \textbf{35} \\
    OpenTrashCanTeleop                  & 26 & 26 & \textbf{26} & 23 & \textbf{26} & \textbf{26} & 24 \\
    PickAndBendPlaceMP                  & 1  & 0  & 5  & \textbf{6}  & 0  & 0  & 0  \\
    PickAndPlaceAndHugContainerTeleop   & 8  & 15 & 11 & 15 & 15 & \textbf{17} & 15 \\
    PushOfficeChairTeleop               & 37 & 36 & 27 & \textbf{33} & 27 & 30 & \textbf{33} \\
    TabletopGraspMP                     & 14 & 15 & 10 & 9  & 14 & 12 & \textbf{20} \\
    TabletopHandoverMP                  & 0  & 0  & 12 & 9  & \textbf{26} & 19 & \textbf{26} \\
    XMovePickTeleop                     & 32 & 35 & \textbf{38} & 26 & 32 & 32 & 30 \\
    \midrule
    \ywrowhighlight
    All 17 tasks (/680)                 & 384 & 376 & 424 & 396 & 413 & 445 & \textbf{453} \\
    \ywrowhighlight
    Success rate (\%)                   & 56.5 & 55.3 & 62.4 & 58.2 & 60.7 & 65.4 & \textbf{66.6} \\
    $\Delta_{30\text{k}}$ (episodes)    & -- & $0$ & $+48$ & $+20$ & $+37$ & $+69$ & $\mathbf{+77}$ \\
    $\Delta_{\text{orig}}$ (episodes)   & -- & -- & $0$ & $-28$ & $-11$ & $+21$ & $\mathbf{+29}$ \\
    \bottomrule
  \end{tabular}
\end{table}

\paragraph{Trajectory generation routes}
SIMPLE's original training set consists of 1{,}483 demonstrations (592k frames at 50\,Hz). Each replacement dataset matches this trajectory count and frame budget, and all continued runs share the same optimization schedule and uniform frame sampling so that only the training data varies. We compare three generation routes:
\begin{itemize}[leftmargin=*,itemsep=1pt,topsep=2pt]
  \item \emph{Edited replay} retains the recorded demonstration commands while perturbing the surrounding scene through resampled distractors, rigid layout shifts, object swaps, or centimeter-scale target, table, and start-pose offsets (with a short approach walk), without invoking $\Comp$.
  \item \emph{Compiled edits} use the same edited and original scenes, with \method compiling new whole-body motions from task specifications (\cref{sec:synthesis}) using grasp candidates and arm priors drawn from the demonstrations. We evaluate both the full pool (\emph{compiled edits, all}) and the subset sharing the exact edited scenes of \emph{Edited replay} one-to-one (\emph{compiled edits, paired}).
  \item \emph{Re-enacted} trajectories remove access to demonstration commands altogether: $\Agent$ infers an action timeline directly from head-camera RGB (matching demonstration contact transitions within a median error of $0.13$--$0.36$\,s), and $\Comp$ compiles the resulting specification inside each episode's benchmark scene.
\end{itemize}

\paragraph{Acceptance, normalization bounds, and training protocol}
An edited replay is accepted whenever its closed-loop rollout succeeds in SIMPLE. Compiled and re-enacted motions are given up to three closed-loop rollout attempts in SIMPLE's MuJoCo environment under an extended generation horizon, varying the grasp candidate or action pacing between attempts; a trajectory is accepted once the task goal is reached with all joints within G1 MJCF position limits ($0.02$\,rad tolerance), and is then rendered at 50\,Hz in Isaac Sim~\cite{mittal2023orbit}. Here, closed-loop task completion and joint-limit compliance take the place of the open-loop $V_{\text{dyn}}$ check, since locomotion is executed through SIMPLE's command interface and SIMPLE's MuJoCo model omits joint torque caps (for example, the original \texttt{PickAndBendPlaceMP} demonstrations already reach 6.2$\times$ and 8.4$\times$ the nominal right- and left-arm limits).

All runs retain the released checkpoint's per-dimension normalization bounds (the 1st--99th percentiles of SIMPLE's original demonstrations) and clip normalized actions to $[-1,1]$. Because $\Comp$ solves waist and arm postures through whole-body IK rather than mimicking demonstrator habits, some compiled postures fall outside these narrow percentiles and are clipped during training. The \emph{compiled edits, filtered} subset isolates this effect by keeping only paired trajectories whose actions stay within the bounds.

All continued runs start from the released 20k-step \psizero checkpoint and train for 10k steps with a global batch size of 256, bf16 precision, AdamW, an unfrozen vision--language backbone, a fixed random seed, official component-wise learning-rate ratios, and a 500-step warmup followed by the cosine schedule ending at $5.27\times 10^{-5}$, sampling frames uniformly across the 17-task dataset. Checkpoints are evaluated on all 17 tasks across four randomization levels (\texttt{L0}, \texttt{L1}, \texttt{L2}, and \texttt{hard}; 40 fixed episodes per task, 680 total) in MuJoCo with on-query Isaac Sim~4.5.0 rendering, executing 24 actions per inference with real-time chunking. Because this public evaluation setup scores the released 20k checkpoint at 56.5\% (compared with 44.1\% under an earlier SIMPLE checker and split), every comparison below is run under this identical setup.

\ifdefined\arxivmode\else
\paragraph{Comparison with published multi-task baselines}
\Cref{tab:supp_simple_16task} places \psizero continued on \method trajectories alongside the five multi-task baselines reported in SIMPLE~\cite{simple_sim}, where \psizero already outperforms DreamZero, Cosmos3-Nano, GR00T N1.6, and $\pi_{0.5}$ by $1.1$--$24.3$ points on the \texttt{L0}--\texttt{L2} average. Because the published numbers on the left come from an earlier evaluator and split whereas our runs on the right use the public \texttt{decoupled-wbc-eval} split (shifting the \psizero anchor from 57.6\% to 59.6\%--61.7\%), comparisons should be read within each block against its own \psizero anchor. Within the public evaluation block, continuing \psizero on \method trajectories raises the \texttt{L0}--\texttt{L2} average to 68.8\% ($+9.2$ points over 30k \psizero and $+7.1$ over 20k), and the margin widens once \texttt{hard} episodes and \texttt{BendPickAndPlaceOnSofaMP} are included (\cref{tab:supp_simple_main}).
\fi

\paragraph{Overall and per-task replacement results}
Under identical training steps, optimizer, seed, and evaluator (\cref{tab:supp_simple_main}), \emph{Re-enacted} reaches 66.6\% (453/680), exceeding the released 30k checkpoint by $+77$ episodes ($+11.3$ points), \emph{Original} by $+29$ episodes ($+4.3$ points; $+35$ over its repeat mean), and \emph{Edited replay} by $+57$ episodes ($+8.4$ points).
The intermediate conditions follow a clear trend: replaying recorded commands in perturbed scenes drops success to 58.2\% (396/680) because the original commands no longer match the modified geometry; re-compiling motions for those scenes improves performance (\emph{compiled edits, all}: 59.4\%, 404/680; \emph{compiled edits, paired}: 60.7\%, 413/680); and removing trajectories whose actions fall outside the demonstration percentiles further lifts the paired subset to 65.4\% (445/680).
\ifdefined\arxivmode
On the 16-task \texttt{L0}--\texttt{L2} subset (\cref{tab:simple_16task}), \emph{Re-enacted} averages 68.8\% ($+9.2$ points over the released 30k \psizero checkpoint), and the margin widens once \texttt{hard} episodes and \texttt{BendPickAndPlaceOnSofaMP} are included (\cref{tab:supp_simple_main}).
\fi

\begin{table}[!htb]
  \centering
  \caption{\textbf{Control experiments and variance calibration on SIMPLE.} Successes are counted across all 680 evaluation episodes. The controls isolate four potential confounders in \cref{tab:supp_simple_main}: additional optimization steps, the continuation recipe, training seed, and rollout stochasticity under frozen weights (where repeated runs agree on 79\%--80\% of episodes).}
  \label{tab:supp_simple_noise}
  \small
  \renewcommand{\arraystretch}{1.14}
  \setlength{\tabcolsep}{10pt}
  \begin{tabular}{@{}llcr@{}}
    \toprule
    \sffamily\bfseries Control factor & \sffamily\bfseries Condition / Checkpoint & \sffamily\bfseries Successes & \sffamily\bfseries $|\Delta|$ \\
    \midrule
    Extra 10k steps  & Released 20k vs.\ 30k           & 384 / 376 & 8  \\
    Recipe alignment & Original data (+5k vs.\ +10k)   & 404 / 424 & 20 \\
    Training seed    & Edited replay (seed 0 / seed 1) & 396 / 397 & 1  \\
    Rollout repeat   & Original data (frozen weights)  & 424 / 412 & 12 \\
    Rollout repeat   & Edited replay (frozen weights)  & 396 / 399 & 3  \\
    \bottomrule
  \end{tabular}
\end{table}

Across individual tasks, \emph{Re-enacted} ranks first or ties for first among continued runs on 9 of 17 tasks, with the largest improvements on \texttt{BendPickAndPlaceOnSofaMP} (15 $\to$ 29/40), \texttt{TabletopHandoverMP} (12 $\to$ 26/40), \texttt{OpenOvenTeleop} (22 $\to$ 35/40), \texttt{TabletopGraspMP} (10 $\to$ 20/40), and \texttt{OpenFaucetTeleop} (28 $\to$ 36/40). One contributing factor is label smoothness, as compiled trajectories exhibit 7--95$\times$ lower waist-command jerk than raw demonstrations.
The overall average also masks two task-specific failure modes tied to fixed benchmark constraints. When IK postures exceed the narrow 1st--99th demonstration percentiles, most notably on \texttt{LocomotionPickBetweenTablesTeleop}, action clipping degrades unfiltered runs (0/40 paired and 3/40 re-enacted, compared with 19/40 after percentile filtering). On \texttt{PickAndBendPlaceMP}, the 1.1--1.8$\times$ slower pace of compiled motions (\cref{sec:conclusion}) causes rollouts to hit the strict 1{,}000-step evaluation cutoff (0/40 vs.\ 5/40).

\paragraph{Control experiments and variance calibration}
To rule out confounding factors and quantify evaluation noise, we run controls covering training length, recipe alignment, random seed, and rollout variance (\cref{tab:supp_simple_noise}):
\begin{enumerate}[leftmargin=*,itemsep=0.5pt,topsep=1.5pt]
  \item \emph{Extra steps and recipe alignment.} Additional optimization steps alone do not improve performance: the released checkpoint drops from 384 to 376/680 between 20k and 30k steps. Applying our continuation recipe to the original data reaches 404/680 at 5k steps and 424/680 at 10k steps, which serves as the same-recipe \emph{Original} control in \cref{tab:supp_simple_main}.
  \item \emph{Training seed.} Changing the training seed shifts total successes by one episode (396 vs.\ 397/680; $\sigma_{\text{seed}} \approx 1$).
  \item \emph{Rollout randomness.} Evaluation stochasticity is the dominant noise source. Under unseeded flow-matching inference, 20\%--21\% of episode outcomes flip across repeated 680-episode evaluations of identical frozen weights (424 vs.\ 412/680, mean 418; 396 vs.\ 399/680), corresponding to a run-to-run standard deviation of $\sigma_{\text{eval}} \approx 9\text{--}12$ episodes (1.4--1.8 points) and a $\ge 24$-episode ($\approx 2\sigma$) significance threshold.
\end{enumerate}
Relative to this noise floor, the overall gains of \emph{Re-enacted} in \cref{tab:supp_simple_main} exceed $6\sigma$ over the released 30k checkpoint ($+77$), reach roughly 2.5--3$\sigma$ over same-recipe continued training on original data ($+29$ vs.\ 424; $+35$ vs.\ the 418 repeat mean), and reach roughly $5\sigma$ over \emph{Edited replay} ($+57$). At the individual task level (40 episodes per task), differences within $\pm 8$ episodes remain within evaluation noise.

\subsection{Multi-View Human-Video VLA Dataset and Protocol}
\label{sec:supp_policy}

\begin{figure}[!htb]
  \centering
  \iflatexml
    \includegraphics[width=0.76\linewidth]{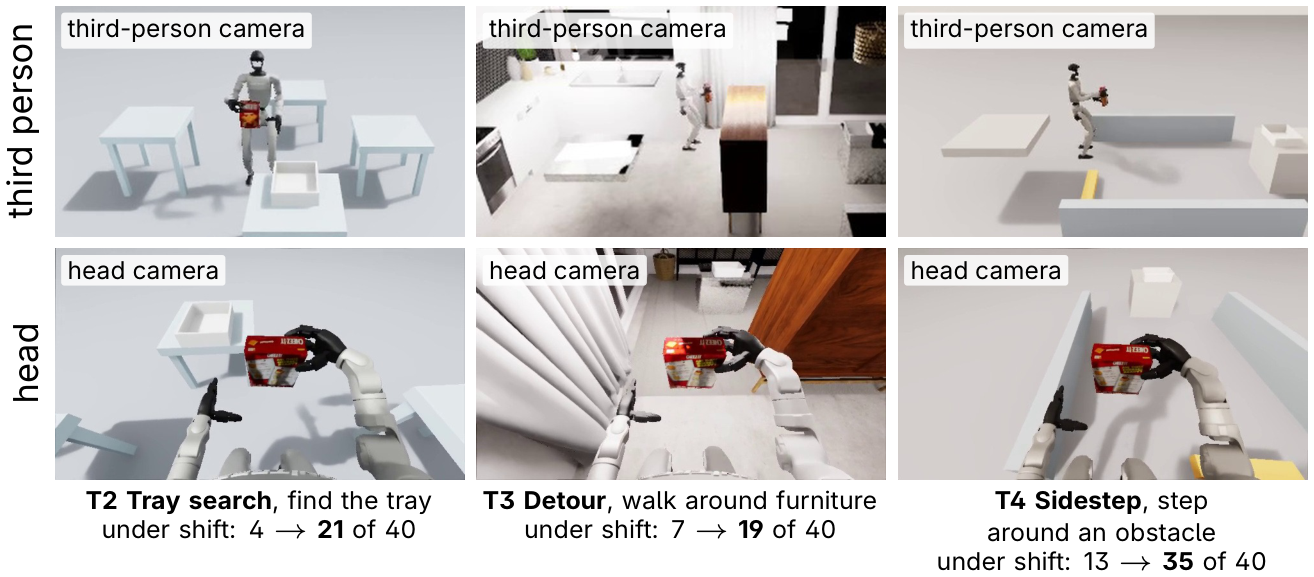}
  \else
    \resizebox{0.72\linewidth}{!}{\input{sec/fig_psi0}}
  \fi
  \caption{\textbf{Paired views of three tasks in \cref{tab:policy}} at the midpoint of carrying: third-person camera (top, cropped around the robot) and synchronized head camera (bottom), where the carried box and downward head pitch occlude the obstacle or tray. Below each column: the task, its main challenge, and shifted-scene successes with the head view alone versus both views.}
  \label{fig:supp_policy}
\end{figure}

Whereas \cref{sec:supp_simple} replaces a benchmark's existing demonstrations, \cref{sec:exp_policy} post-trains from human videos without teleoperation. \Cref{tab:supp_policy_data} summarizes the resulting dataset across five obstacle-constrained box-carrying scenarios instantiated in SIMPLE~\cite{simple_sim}\ifdefined\arxivmode{} (results in \cref{tab:policy}, paired views in \cref{fig:supp_policy})\fi.
The source videos were recorded indoors by consenting adults with no identifiable faces or personal information and were treated as exempt from IRB review as non-biometric task recordings; all other videos used in this paper come from public datasets~\cite{ace_data,v2d_challenge,xie2026grail,simple_sim}.
Rather than recording 500 separate human demonstrations, $\Agent$ authors task specifications from the captured videos and programmatic 3D edits (\cref{sec:augment}) vary obstacle positions, tray locations, and room layouts to compile 100 verified episodes per task, rendered at 50\,Hz in Isaac Sim~\cite{mittal2023orbit} from synchronized egocentric and third-person cameras with whole-body action commands from $\xexe$.

\begin{table}[!htb]
  \centering
  \begin{minipage}[t]{0.46\linewidth}
    \centering
    \caption{\textbf{Multi-view VLA post-training dataset} (\cref{sec:exp_policy}): 500 verified \method trajectories (90 train / 10 val per task), rendered in Isaac Sim~\cite{mittal2023orbit} at 50\,Hz.}
    \label{tab:supp_policy_data}
    \footnotesize
    \renewcommand{\arraystretch}{1.15}
    \setlength{\tabcolsep}{5.2pt}
    \begin{tabular}{@{}llrr@{}}
      \toprule
      \sffamily\bfseries Task & \sffamily\bfseries Scenario & \sffamily\bfseries Eps. & \sffamily\bfseries Mean dur. \\
      \midrule
      T1 & T-junction         & 100 & 24.5\,s \\
      T2 & Tray search        & 100 & 19.0\,s \\
      T3 & Detour (5 layouts) & 100 & 27.4\,s \\
      T4 & Sidestep           & 100 & 23.7\,s \\
      T5 & Narrow gap         & 100 & 34.1\,s \\
      \midrule
      \ywrowhighlight
      \textbf{All} &          & \textbf{500} & \textbf{25.8\,s} \\
      \bottomrule
    \end{tabular}
  \end{minipage}\hfill
  \begin{minipage}[t]{0.51\linewidth}
    \centering
    \caption{\textbf{Closed-loop VLA evaluation (\psizero)} on the five SIMPLE~\cite{simple_sim} tasks in \cref{tab:supp_policy_data}, post-trained on the same 500 zero-teleoperation \method trajectories.}
    \label{tab:policy}
    \footnotesize
    \renewcommand{\arraystretch}{1.15}
    \setlength{\tabcolsep}{4.0pt}
    \begin{tabular}{@{}lccccccc@{}}
      \toprule
      & & \multicolumn{5}{c}{\sffamily\bfseries Shifted scenes (/40)} & \\
      \cmidrule(lr){3-7}
      \sffamily\bfseries Supervision & \sffamily\bfseries ID\,\% & T1 & T2 & T3 & T4 & T5 & \sffamily\bfseries Shift\,\% \\
      \midrule
      Ego view only         & 48 & 15 & 4  & 7  & 13 & 8 & 23.5 \\
      \ywrowhighlight
      \textbf{Paired views} & \textbf{86} & \textbf{27} & \textbf{21} & \textbf{19} & \textbf{35} & 8 & \textbf{55.0} \\
      \bottomrule
    \end{tabular}
  \end{minipage}
\end{table}

Closed-loop evaluation uses 10 fixed-seed in-distribution episodes and 40 unseen shifted episodes per task (8 each for novel layouts, assets, surface materials, lighting, and all four combined; \cref{tab:policy}). Both policies share the same dataset split, action targets, training schedule, and evaluation seeds, isolating the effect of camera input. With egocentric RGB alone, the carried box and downward head pitch occlude nearby floor obstacles and distant trays; adding the synchronized third-person view resolves this occlusion across T1--T4, whereas T5 remains limited by lateral gait drift inside the narrow corridor rather than visibility (\cref{sec:exp_policy,sec:conclusion}).

\section{Additional Re-enactment Analyses, Ablations, and Cost}
\label{sec:supp_analysis}

\subsection{Category Breakdown, Overlap Protocol, and Ablations}
\label{sec:supp_ablation}

\paragraph{Category breakdown and held-out split}
Across the four activity categories of the dual-view ACE benchmark (\cref{tab:reenact}), physical feasibility (\emph{Phys.}) reaches 100.0\% on walking, 91.7\% on pick-and-place, 82.5\% on carrying, and 78.1\% on pushing and articulated doors/drawers, where tight handle clearances and constrained door arcs account for most remaining failures.
Partitioning ACE into clips used during pipeline development and clips held out until $\Comp$, $\Ver$, and $\Lib$ were frozen yields 86.0\% \emph{Phys.} on the development split and 91.1\% on the held-out split, indicating no overfitting to development clips.

\begin{table}[htbp]
  \centering
  \begin{minipage}[t]{0.46\linewidth}
    \centering
    \caption{\textbf{Iterative specification repair} across revision rounds (\cref{eq:search}) on eight head-camera clips (two per category) under the frozen pipeline.}
    \label{tab:supp_rev}
    \footnotesize
    \renewcommand{\arraystretch}{1.15}
    \setlength{\tabcolsep}{8pt}
    \begin{tabular}{@{}lcc@{}}
      \toprule
      \sffamily\bfseries Revision stage & \sffamily\bfseries Kin.\,(\%)\,$\uparrow$ & \sffamily\bfseries Dyn.\,(\%)\,$\uparrow$ \\
      \midrule
      Initial draft ($k=0$)   & 62.5  & 62.5 \\
      After round 1 ($k=1$)   & 75.0  & 62.5 \\
      After round 2 ($k=2$)   & 75.0  & 62.5 \\
      \ywrowhighlight
      \textbf{After round 3 ($k=3$)} & \textbf{100.0} & \textbf{87.5} \\
      \bottomrule
    \end{tabular}
  \end{minipage}\hfill
  \begin{minipage}[t]{0.50\linewidth}
    \centering
    \caption{\textbf{Chained segmentation} vs.\ unsegmented and independent compilation on the multi-stage ACE subset. A boundary jump exceeds $0.05$\,rad or $1$\,cm.}
    \label{tab:supp_seg}
    \footnotesize
    \renewcommand{\arraystretch}{1.15}
    \setlength{\tabcolsep}{6pt}
    \begin{tabular}{@{}lccc@{}}
      \toprule
      \sffamily\bfseries Compilation mode & \sffamily\bfseries Kin.\,$\uparrow$ & \sffamily\bfseries Dyn.\,$\uparrow$ & \sffamily\bfseries Jumps\,$\downarrow$ \\
      \midrule
      Whole take (unsegmented)  & \textbf{100.0} & 50.0 & --   \\
      Independent segments      & 90.6  & 84.4 & 88.9 \\
      \ywrowhighlight
      \textbf{Chained segments} & \textbf{100.0} & \textbf{87.5} & \textbf{0.0} \\
      \bottomrule
    \end{tabular}
  \end{minipage}
\end{table}

\paragraph{Overlap test and \cref{tab:ablation} protocol}
In \cref{fig:overlap}a, SONIC~\cite{luo2025sonic} tracks the 29-DoF body reference in closed loop, terminating early if the root or any end-effector drifts beyond 0.25\,m or root orientation deviates beyond 1\,rad.
In \cref{tab:ablation}, every row compiles the same 80-segment suite (48 single-stage ACE clips and 32 segments from multi-stage takes) with the official Dex3-1 hand model under identical $V_{\text{dyn}}$ settings (Savitzky--Golay derivatives and torque-minimizing double-support wrench allocation). Iterative refinement performs six pelvis-shift passes down to 1\,mm, compared with three passes down to 2\,mm in the point-mass baseline.
Under load-aware floating-base inverse dynamics, the ZMP computed by $\Comp$ in Pinocchio~\cite{carpentier2019pinocchio} matches MuJoCo's verifier to a median difference of 0.003\,mm (94\% of frames within 0.1\,mm), eliminating planner--verifier ZMP discrepancy.

\paragraph{Specification repair and segment chaining}
\Cref{tab:supp_rev} tracks eight head-camera clips (two per activity category) across revision rounds (\cref{eq:search}) under the frozen pipeline. All initial drafts already pass $V_{\text{spec}}$ and $V_{\text{pre}}$, and any draft passing $V_{\text{kin}}$ but failing $V_{\text{dyn}}$ runs bounded local re-planning before escalating to $\Agent$ (\cref{sec:synthesis}). Across three rounds, kinematic validity rises from 62.5\% ($k=0$) to 100.0\% ($k=3$) and dynamic validity from 62.5\% to 87.5\%. Early failures stem mainly from monocular depth ambiguity (arms clipping cabinets during turns, low table heights, or out-of-reach handles), which $\Agent$ resolves by adjusting stances, surface heights, or hand assignments. The single remaining $V_{\text{dyn}}$ failure is a borderline waist-torque peak slightly above the 80\% limit that requires a layout revision beyond local re-planning.

\Cref{tab:supp_seg} evaluates segment chaining on the multi-stage ACE subset. Compiling an entire take without segmentation fails $V_{\text{dyn}}$ on 50.0\% of takes because a single abrupt transition invalidates the whole sequence, whereas compiling segments independently introduces pose discontinuities at 88.9\% of segment boundaries (median 0.29\,rad joint jump and 4.4\,cm pelvis shift). Chaining segments at event boundaries removes boundary jumps (0.0\%), isolates failures locally, and reaches 87.5\% dynamic validity.

\subsection{Semantic Compliance Tiers, Audit, and Runtime Cost}
\label{sec:supp_tiers}

\begin{table}[htbp]
  \centering
  \begin{minipage}[t]{0.52\linewidth}
    \centering
    \caption{\textbf{Semantic compliance tiers.} $\Comp$ and $\Ver$ remain identical across all tiers; the post-render self-check compares rendered keyframes against the source video. \emph{High} is the default used in the main paper.}
    \label{tab:supp_tiers}
    \footnotesize
    \renewcommand{\arraystretch}{1.14}
    \setlength{\tabcolsep}{4.0pt}
    \begin{tabular}{@{}llll@{}}
      \toprule
      \sffamily\bfseries Setting & \sffamily\bfseries Low & \sffamily\bfseries Medium & \sffamily\bfseries High (default) \\
      \midrule
      Input         & RGB + caption   & RGB only        & RGB only \\
      Frame grid    & 1.0\,s (1\,fps) & 0.5\,s (2\,fps) & 0.25\,s (4\,fps) \\
      Action unit   & sub-task        & contact event   & contact + gait \\
      Scene layout  & task furniture  & route topology  & room layout \\
      3D assets     & category proxy  & category + color & matched mesh \\
      Self-check    & --              & action \& order & + spatial layout \\
      \bottomrule
    \end{tabular}
  \end{minipage}\hfill
  \begin{minipage}[t]{0.45\linewidth}
    \centering
    \caption{\textbf{Authoring and execution cost per take by tier} on eight ACE clips (two per category). \emph{Final run} covers compilation, $V_{\text{kin}}/V_{\text{dyn}}$, dual-view rendering, and encoding, before appearance transfer.}
    \label{tab:supp_tier_cost}
    \footnotesize
    \renewcommand{\arraystretch}{1.14}
    \setlength{\tabcolsep}{6.2pt}
    \begin{tabular}{@{}lccccc@{}}
      \toprule
      & \multicolumn{2}{c}{\sffamily\bfseries Authoring} & \multicolumn{2}{c}{\sffamily\bfseries Final (min)} & \\
      \cmidrule(lr){2-3}\cmidrule(lr){4-5}
      \sffamily\bfseries Tier & Steps & Min & Wall & CPU & $V_{\text{dyn}}$ \\
      \midrule
      Low    & 13  & --   & 4.5 & 31.9 & 8/8 \\
      Medium & 19  & --   & 5.1 & 34.4 & 7/8 \\
      \ywrowhighlight
      \textbf{High} & \textbf{107} & \textbf{24.0} & \textbf{7.7} & \textbf{49.4} & \textbf{8/8} \\
      \bottomrule
    \end{tabular}
  \end{minipage}
\end{table}

Physical feasibility alone does not guarantee that a compiled motion matches the actions observed in the source video. To trade semantic fidelity against authoring and rendering cost, \method supports three semantic compliance tiers (\emph{low}, \emph{medium}, and \emph{high}; \cref{tab:supp_tiers}, \cref{sec:impl,sec:conclusion}), with \emph{high} used as the default in the main paper. Because $\Comp$ and $\Ver$ are identical across tiers, P1 and P2 hold in all settings while task fidelity varies with the tier.

\paragraph{Semantic compliance audit}
A manual audit of all physically valid \emph{high}-tier ACE runs shows that 88.8\% match the human's task semantics (95.2\% from the head camera and 82.5\% from the room camera). Room-camera misses mainly occur when the actor exits the frame or furniture occludes a tabletop grasp, whereas head-camera misses stem from rapid head turns or unsupported postures such as sitting (\cref{sec:conclusion}).
At the sub-event level (mean 5.7 observed events per clip), 59.2\% map one-to-one onto a primitive, 23.9\% rely on verb-table approximations (such as single-hand execution or a handle proxy for thin rims), and 16.9\% are held or omitted, primarily involving deformable objects, button presses, or fine in-hand motions outside our eleven rigid-body primitives. The clip-level 88.8\% rate should therefore be interpreted alongside this breakdown: most clips reproduce the overall task goal, while some individual sub-actions are approximated or simplified.

\paragraph{Session budget and runtime cost}
\emph{High}-tier authoring operates under a 45-minute session budget (\cref{sec:impl}); across ACE, $\Agent$ used $K\in[0,6]$ revision rounds, with 96\% of runs finishing within $K\leq 3$. On the eight-clip tier benchmark (\cref{tab:supp_tier_cost}), moving from \emph{low} to \emph{high} increases final-run wall time from 4.5 to 7.7\,min (31.9 $\to$ 49.4\,min CPU, driven by 32-sample asset rendering) and agent effort from 13 to 107 steps (24.0\,min authoring, or $\approx$ 32\,min end-to-end before appearance transfer).
Across the full \emph{high}-tier ACE batch, single-take sessions averaged 32.0\,min (119 tool steps, 37 visual inspections, and $\ge$ 1.06M input tokens), corresponding to $\approx$ 51\,min per valid dual-view sequence once rejected attempts are accounted for. Although substantially heavier than a single reconstruction forward pass, this one-time authoring cost is amortized whenever programmatic 3D edits (\cref{sec:augment}) or appearance transfers expand a specification into many demonstrations.

\subsection{Post-Transfer Consistency Filter}
\label{sec:supp_region}

Depth-conditioned appearance transfer~\cite{nvidia2026cosmos3,nvidia2026cosmossim} (\cref{sec:grounding}) can occasionally hallucinate foreground details or shift object silhouettes, breaking alignment with the inherited 3D labels. To filter such artifacts, we run the same perception models on both $O_{\text{sim}}$ and $O$, retaining $O$ only when every frame satisfies two criteria:
(i)~monocular depth~\cite{chen2025videodepthanything} estimated on $O$ stays within 1.5$\times$ the scale-invariant RMSE that the same model achieves on $O_{\text{sim}}$ against rendered depth $D$; and
(ii)~open-vocabulary instance masks~\cite{liu2024groundingdino,ravi2024sam2} achieve IoU $\ge 0.7$ on the robot and $\ge 0.5$ on the manipulated object.
Note that the 0.97 median arm-mask IoU and 3.3\% relative depth error reported in \cref{sec:exp_diversity} are measured over retained clips after filtering.

\section{Method, Verification, and System Reference}
\label{sec:supp_method_ref}

\subsection{Specification Language and Authoring}
\label{sec:supp_spec}

\paragraph{Schema and primitive set}
Each specification $\spec\in\Spec$ is stored as a human-readable \texttt{.toml} file consisting of one shared scene block and one or more sequential segment blocks. The scene block declares static and movable furniture, articulated fixtures (faucets, hinged doors, sliding drawers), and manipulable objects with their category, appearance, metric dimensions, initial state, and support relations; subsequent segments may introduce additional furniture as the robot moves into new areas. Each segment schedules timed actions from eleven primitives (\texttt{walk}, \texttt{pick}, \texttt{place}, \texttt{relocate}, \texttt{fill}, \texttt{pour}, \texttt{open}, \texttt{close}, \texttt{push}, \texttt{pull}, and \texttt{hold}), specifying the target object, support or fixture, and active hand(s).

\paragraph{Event parsing and robot-scaled scenes}
From sampled RGB frames, $\Agent$ logs hand--object contact transitions and body locomotion (walking, turning, bending) and maps each event to a primitive using $\Lib$'s verb table (for example, decomposing a two-hand transfer into \texttt{place} followed by \texttt{pick}). Observed event ordering is preserved, action durations are stretched only when joint-velocity or gait bounds require slower execution, and occluded objects change state in $\spec$ only when subsequent frames confirm displacement.
Vertical surface heights are scaled by the robot-to-human stature ratio ($\approx 0.8$), and thin-rimmed items (pans, lids, trays) are assigned a small handle proxy so the three-fingered hand can form a stable grasp. Accordingly, the instantiated 3D scene approximates the source room, and all exported labels are exact with respect to this compiled scene rather than the room's unobserved metric geometry.

\subsection{Verification Checks and Thresholds}
\label{sec:supp_checks}

Verification $\Ver$ executes four gates ordered from lowest to highest computational cost (\cref{sec:synthesis}) so invalid drafts are rejected early:
\begin{itemize}[leftmargin=*,itemsep=1pt,topsep=1.5pt]
  \item \textbf{Specification check $V_{\text{spec}}$} ($\sim$1\,s): furniture non-overlap; object support and clearance from edges and neighbors; graspable sizes and reachable surface heights against $\Lib$; gait-feasible walking windows; obstacle-free paths across segments.
  \item \textbf{Reachability pre-check $V_{\text{pre}}$} ($\sim$10\,s): whole-body IK from the planned stance for every grasp and placement, without solving intermediate frames; carried objects swept along walking routes to catch coarse collisions.
  \item \textbf{Kinematic check $V_{\text{kin}}$} (every frame of $\xref$): mesh penetration $\le 2$\,mm across hand--object, object--surface, object--object, and foot--floor contacts, with collision-free robot--scene clearance; URDF/MJCF joint position and speed limits; hand tracking error $\le 4$\,mm during contact; stance-foot slip $\le 2$\,mm; static support for ungrasped objects (doors and drawers move only under contact); horizontal CoM inside the double-support polygon; exact state continuity across segment joins; zero finger self-collision, stray finger--object overlap $\le 0.5$\,mm, and opposing thumb--finger contacts in every grasp.
  \item \textbf{Dynamic and grasp check $V_{\text{dyn}}$} (MuJoCo~\cite{todorov2012mujoco}): full rigid-body inverse dynamics with held-object loads and interaction wrenches, requiring a ZMP margin $\ge 1$\,cm, ground-reaction wrenches inside foot friction cones up to a residual $\le 2\%$ of body weight (under torque-minimizing double-support allocation), joint speeds within URDF bounds, and joint torques $\le 80\%$ of actuator limits. In parallel, robot--object co-simulation models the Dex3-1 fingers as torque-limited position servos using official limits, collision hulls, and gains~\cite{unitree_ros}; grasped objects must remain held within friction cones below $80\%$ of finger torque caps, and released objects must settle stably. Co-simulated finger trajectories are written back to $\xexe$ and pass a final check before acceptance.
\end{itemize}
Each failed check outputs the gate name, frame index, active action, and colliding or overloaded bodies (\eg, \emph{``$V_{\text{kin}}$: left middle finger 1.1\,cm inside the cup at frame 365 during pick''}), giving $\Agent$ targeted feedback for specification repair.

\subsection{Motion Compiler and Rendering Details}
\label{sec:supp_compiler}

\paragraph{Sequential whole-body IK and grasp selection}
At 20\,fps, $\Comp$ expands each primitive into footstep, pelvis, wrist, and finger targets and solves IK sequentially: legs first (tracking footsteps and pelvis), then the leading arm jointly with the 3-DoF waist, and finally the trailing arm. Per-step velocity limits suppress frame-to-frame IK branch switches, with any residual discontinuity caught by $V_{\text{kin}}$. Planned stances keep the knees, torso, and swept arms clear of furniture and orient the robot toward the workspace at the end of each walk. Candidate grasps are drawn from five families (one-hand side wrap, two-hand hold, top-down grasp, handle hook, and palm-on-edge push); single-hand candidates are ranked by reachability and an arm-posture prior fit to G1 teleoperation data~\cite{unitree_g1dex3}, while physical feasibility is determined solely by $\Ver$.

\paragraph{Local dynamic re-planning and render check}
When $\xref$ passes $V_{\text{kin}}$ but fails $V_{\text{dyn}}$, $\Comp$ attempts up to three local re-planning rounds (\cref{sec:synthesis}), adjusting one parameter per round in fixed order (grasp selection, action duration, gait cadence, ZMP margin, stance posture, or carried-object torso offset). An update is retained only if it reduces dynamic violations without introducing $V_{\text{kin}}$ failures; unresolved cases are escalated to $\Agent$ (\cref{eq:search}).
Each asset uses the same scaled mesh from $\Lib$ for rendering and, via convex decomposition, for collision checking and co-simulation. Before exporting RGB and depth, camera extrinsics, link transforms, and object bounding boxes are read back from the renderer and verified against $\xexe$ within $5$\,mm.

\paragraph{Deterministic execution and agent interface}
Fixed solver seeds ensure that compilation, verification, and rendering are deterministic given a specification, with intermediate outputs hash-cached by specification, configuration, and code version. Because $\Agent$ interacts with the engine exclusively through plain-text \texttt{.toml} specifications, CLI invocations of $V_{\text{spec}}$, $V_{\text{pre}}$, $\Comp$, $V_{\text{kin}}$, and $V_{\text{dyn}}$, and structured failure reports, specification authoring remains cleanly separated from the physics and rendering backend.

\ifdefined\arxivmode\else
\section*{LLM Usage Statement}

Consistent with the main paper's LLM Usage Statement, Claude Opus 5.5 and Gemini 4 Carbon (accessed in Cursor) were used for prose editing, table formatting, and layout scripts for \cref{fig:supp_videos}. All experimental designs, numerical results, citations, and conclusions were produced and verified by the authors.
\fi

\end{document}